\documentclass[10pt,twocolumn,letterpaper]{article}

\usepackage[pagenumbers]{cvpr} % To force page numbers, e.g. for an arXiv version

\definecolor{cvprblue}{rgb}{0.21,0.49,0.74}
\usepackage[pagebackref,breaklinks,colorlinks,allcolors=cvprblue]{hyperref}

\usepackage[utf8]{inputenc} % allow utf-8 input
\usepackage[T1]{fontenc}    % use 8-bit T1 fonts
\usepackage{hyperref}       % hyperlinks
\usepackage{url}            % simple URL typesetting
\usepackage{booktabs}       % professional-quality tables
\usepackage{amsfonts}       % blackboard math symbols
\usepackage{nicefrac}       % compact symbols for 1/2, etc.
\usepackage{microtype}      % microtypography
\usepackage{xcolor}         % colors

\usepackage{graphicx}
\usepackage{booktabs}

\usepackage[accsupp]{axessibility}  % Improves PDF readability for those with disabilities.

\usepackage{hyperref}

\usepackage{orcidlink}

\usepackage{booktabs}
\usepackage{graphicx}
\usepackage[table]{xcolor}
\usepackage{pifont}
\usepackage{xspace}
\usepackage{colortbl}
\usepackage{multirow}
\usepackage{caption}
\usepackage{pifont}

\usepackage{algorithm}
\usepackage{algpseudocode}
\usepackage[most]{tcolorbox}
\usepackage{tikz}
\usetikzlibrary{tikzmark,calc}

\newtcolorbox{cometgroup}{
    colback=black!4,
    colframe=black!4,
    boxrule=0pt,
    arc=1mm,
    left=4pt,
    right=4pt,
    top=4pt,
    bottom=4pt,
    before skip=4pt,
    after skip=4pt
}

\definecolor{GreenColor}{rgb}{0.137,0.573,0.565}
\definecolor{yzybest}{rgb}{0.98, 0.8, 0.8}
\definecolor{yzysecond}{rgb}{0.99, 0.88, 0.77}
\definecolor{tocred}{RGB}{149,0,0}

\def\confName{CVPR}
\def\confYear{2027}

\title{\protect\raisebox{-0.2em}{
        \protect\includegraphics[height=1.5em]{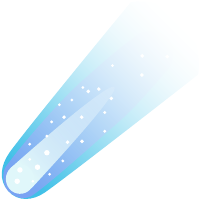}
    }\,COMET: Compositional Memory for Temporally Consistent World Models}

\author{
Jing Gao,\negmedspace\textsuperscript{1,2}
Wei Wang,\negmedspace\textsuperscript{1,2 $\dagger$}
Xuecheng Nie,\negmedspace\textsuperscript{3}
Luoqi Liu\textsuperscript{3} \vspace{1ex} \\
\textsuperscript{1}Institute of Information Science, Beijing Jiaotong University \\
\textsuperscript{2}Visual Intelligence + X International Cooperation Joint Laboratory of the Ministry of Education \\
\textsuperscript{3}MT Lab, Meitu Inc.
}
\begin{document}

\twocolumn[{
    \renewcommand\twocolumn[1][]{#1}
    \vspace{-1em}
    \maketitle
    \begin{center}
        \captionsetup{type=figure}
        \centering
        \includegraphics[width=1.0\textwidth]{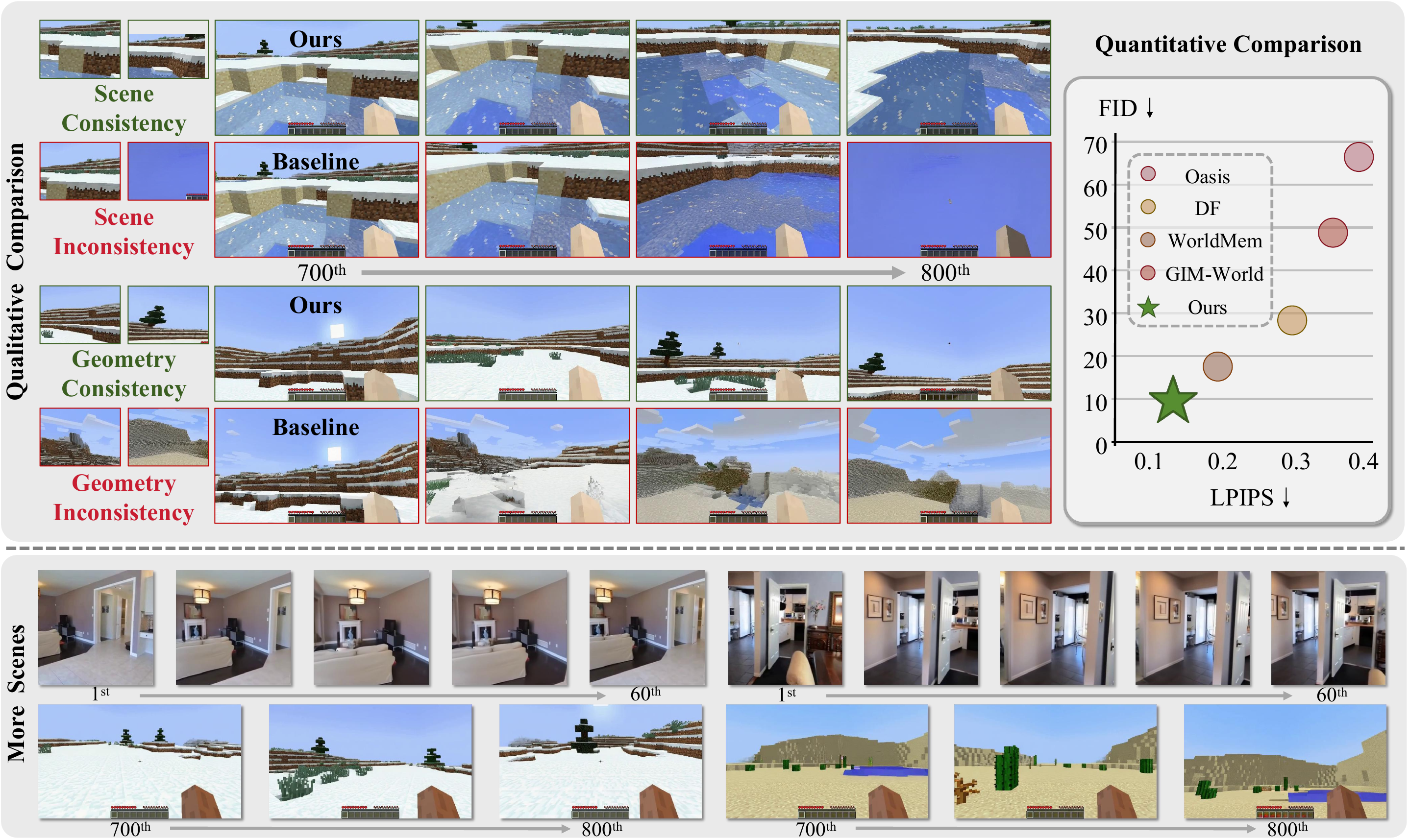}
        \vspace{-2em}
        \caption{
        \textbf{COMET enables temporally consistent video world modeling.} \textbf{Top:} Qualitative and quantitative comparisons with baselines show that our method better preserves scene and geometric consistency during long-horizon generation. \textbf{Bottom:} Additional visualizations across diverse Minecraft environments and real-world scenes showcase the effectiveness and generalization of our method.
}
        \label{fig:teaser}
    \end{center}
}]

\maketitle

\begingroup
\renewcommand{\thefootnote}{\fnsymbol{footnote}}
\footnotetext[2]{Corresponding Author.}
\endgroup

\begin{abstract}
Interactive exploration with video world models has recently attracted considerable attention, yet maintaining spatial consistency over long horizons remains challenging, especially when revisiting previously explored scenes.
We propose COMET, a compositional memory framework for spatially consistent world generation.
By integrating spatial structure across historical observations, COMET constructs compositional memories that represent different spatial components of the scene.
Conditioned on the target camera and action sequence, our method predicts target-view memories and incorporates them into the DiT backbone through memory attention.
Guidance from these compositional memories enables the model to balance the contributions of different spatial regions, thereby maintaining both local detail fidelity and global spatial consistency across short-term generation and long-term revisits.
Experiments on Minecraft demonstrate the effectiveness of our framework, while additional evaluations on real-world scenes further highlight its generalization across different scene domains.

\end{abstract}
% \vspace{-5pt}
\section{Introduction}
\label{sec:intro}

Video world models enable interactive exploration of generated environments through user-specified actions and camera movements~\cite{feng2026matrix,li2025hunyuan,sun2025worldplay,che2025gamegen,yu2025gamefactorly}. Such exploration requires the ability to maintain spatial consistency across changing viewpoints~\cite{ren2025gen3c,zhang2025world,yu2024viewcrafter,xu2024camco,yu2024wonderjourney}. This capability is essential for developing persistent and coherent world simulators, with potential applications in embodied AI~\cite{bar2025navigation,alonso2024diffusion,hafner2025mastering} and interactive games~\cite{yang2023learning,bruce2024genie,valevski2408diffusion}. However, as exploration extends over long temporal horizons, maintaining this consistency remains a fundamental challenge, particularly when revisiting previously explored scenes~\cite{wu2026video,po2025long,wu2026world,gao2026list3r}.

Recent studies have explored various memory mechanisms to maintain long-term consistency in video world models.
Frame-retrieval methods selectively reuse historical observations, but their frame-centric representations lack stable geometric structures across viewpoints~\cite{yu2025context,chen2026learning,sun2025worldplay,fu2026plenoptic}.
Explicit 3D memories reconstruct scene geometry to provide spatial guidance for generation, yet remain sensitive to reconstruction errors and dynamic scene changes~\cite{ren2025gen3c,wu2026video,zhao2026spatia,zhang2026worldstereo}.
Implicit memories encode historical observations into learned latent representations, capturing long-term scene information and cross-view dependencies~\cite{po2025long,lillemark2026flow,cai2026mixture,yang2025longlive}.
Recent geometry-aware methods further incorporate pretrained geometric features and geometric supervision to enhance spatial representations~\cite{chen2024diffusion,du2026videogpa,huang2026gen3r,hu2026geometry,wei2026geometry}.
However, these methods primarily focus on geometric prediction, with less emphasis on organizing and leveraging region-specific geometric information as humans do when remembering scenes.
% However, these methods primarily focus on geometric prediction, with less emphasis on organizing and leveraging region-specific geometric information to guide video generation.

Humans construct coherent cognitive maps of complex environments by organizing local spatial regions and their relationships~\cite{farzanfar2023cognitive,epstein2017cognitive,bellmund2018navigating}.
Inspired by this principle of human spatial cognition~\cite{peer2021spatial,marchette2014anchoring,peer2021structuring}, we propose \textbf{COMET}: Compositional Memory for Temporally Consistent World Models, a framework that organizes the geometric structures of different scene regions into compositional memories to guide spatially consistent world simulation.
By modeling geometric structures at the regional level, this memory mechanism enables the model to capture and reuse fine-grained spatial information, thereby better preserving scene details and long-term spatial consistency.

Specifically, given geometry-aware features learned from historical observations, we construct slot-based compositional memories to capture the spatial structures of different scene regions. By jointly aggregating information across viewpoints, these memories organize regional geometric information into reusable scene components. Based on these memories, we predict target-view memories conditioned on the target camera and action sequence, modeling the evolution of spatial composition. With these target-view memories, we guide the DiT generation process through memory attention, allowing the model to leverage region-specific geometric information while encouraging balanced contributions from different spatial components.

% Specifically, we learn spatial geometric features from historical observations under the supervision of a pretrained geometry model to capture scene structure across viewpoints. We aggregate these features into a compact set of regional memories, which serve as compositional components of the scene. To draw on these components when predicting a target frame, we introduce a memory predictor that queries the regional memories according to the camera pose and action sequence. The predictor models interactions among the memories through slot-wise attention to compose a scene state for the target viewpoint. We inject the resulting regional features into the diffusion backbone through cross-attention to guide the generation of new frames with the geometric information retained in different regional memories.

We primarily evaluate COMET on Minecraft~\cite{fan2022minedojo} for long-horizon interactive scene generation. Experimental results demonstrate improvements in local detail fidelity and long-horizon spatial consistency, as shown in Fig.~\ref{fig:teaser}. In addition, we evaluate our method on RealEstate10K~\cite{zhou2018stereo} to further validate its generalization to real-world scenes.

Our contributions are summarized as follows:
\begin{itemize}
    \item We propose COMET, an effective memory mechanism that moves beyond conventional geometric prediction to organize and utilize regional geometric structures.

    \item We introduce a memory-guided generation architecture that constructs compositional memories to explicitly balance the contributions of different spatial components.
    
    \item We evaluate our method on Minecraft and RealEstate10K, demonstrating spatial consistency in interactive environments and generalization to real-world scenes.

\end{itemize}

\section{Related Work}
\label{sec:related}

\subsection{Video World Models}

\paragraph{Autoregressive video models.} Autoregressive video models progressively generate future frames conditioned on historical observations~\cite{voleti2022mcvd,harvey2022flexible,hong2022cogvideo,liang2022nuwa,kondratyuk2312videopoet,yu2026videomar}.
Early approaches enabled long-video generation through iterative prediction, but struggled to maintain visual fidelity~\cite{ho2022video,he2022latent,blattmann2023align,weng2024artv,ge2022long,yang2023video,henschel2025streamingt2v,yoo2023towards}.
Recent approaches improve generation quality and stability through flexible noise scheduling and causal history conditioning~\cite{gao2024vid,chen2024diffusion,song2025history,yin2025slow,huang2026self,sun2025ar,liu2026rolling,ma2026flex,zhu2026causal}.

\paragraph{Interactive video world models.} Interactive video world models incorporate user actions and camera controls to enable controllable environment simulation~\cite{kim2020learning,bruce2024genie,wu2024ivideogpt,alonso2024diffusion,kim2021drivegan,micheli2022transformers,yang2023learning}.
Recent advances in video generation have enabled interactive simulation of increasingly complex game environments~\cite{decart2024oasis,che2025gamegen,yu2025gamefactorly,sun2025worldplay,huang2025vid2world,chen2026learning,mao2026yume1}.
However, maintaining spatial consistency during long-horizon exploration and scene revisits remains a fundamental challenge.

% Building upon advances in video generation, interactive video world models incorporate user actions and camera controls to simulate dynamic environments（需要引用，可以使一些比较早期并且经典的工作）.
% 近期的视频生成进展使得复杂游戏环境中的交互式世界模型成为可能（引用），像minecraft这样的数据集提供了一个很好的研究环境for its丰富的游戏场景和动作交互模型。~\cite{kim2020learning,bruce2024genie,wu2024ivideogpt,alonso2024diffusion,decart2024oasis,valevski2025diffusion,che2025gamegen,yu2025gamefactorly,sun2025worldplay}.
% However, maintaining spatial consistency during long-horizon exploration and scene revisits remains a fundamental challenge.

\subsection{Memory Mechanisms in Video World Models}
To address long-term inconsistency, recent studies have explored various memory mechanisms for preserving historical scene information.
Frame-retrieval approaches reuse selected historical observations for long-horizon generation~\cite{yu2025context,chen2026learning,sun2025worldplay,fu2026plenoptic}. Explicit memory reconstructs and stores historical scene geometry to provide spatial guidance for viewpoint-dependent generation~\cite{ren2025gen3c,wu2026video,zhao2026spatia,zhang2026worldstereo,huang2025memory}. Implicit memory encodes historical observations into learned latent representations that capture long-range scene information and temporal dependencies~\cite{po2025long,lillemark2026flow,cai2026mixture,yang2025longlive}. Recent geometry-aware approaches further incorporate pretrained geometric features, geometric supervision, or camera-conditioned readout into learned representations~\cite{chen2024diffusion,du2026videogpa,huang2026gen3r,hu2026geometry,wei2026geometry}.
However, these approaches primarily focus on geometric prediction, whereas our method explicitly organizes and leverages geometric information through compositional memories.

\section{Methods}
\label{sec:methods}

\begin{figure*}[t]
  \centering
  \includegraphics[width=\textwidth]{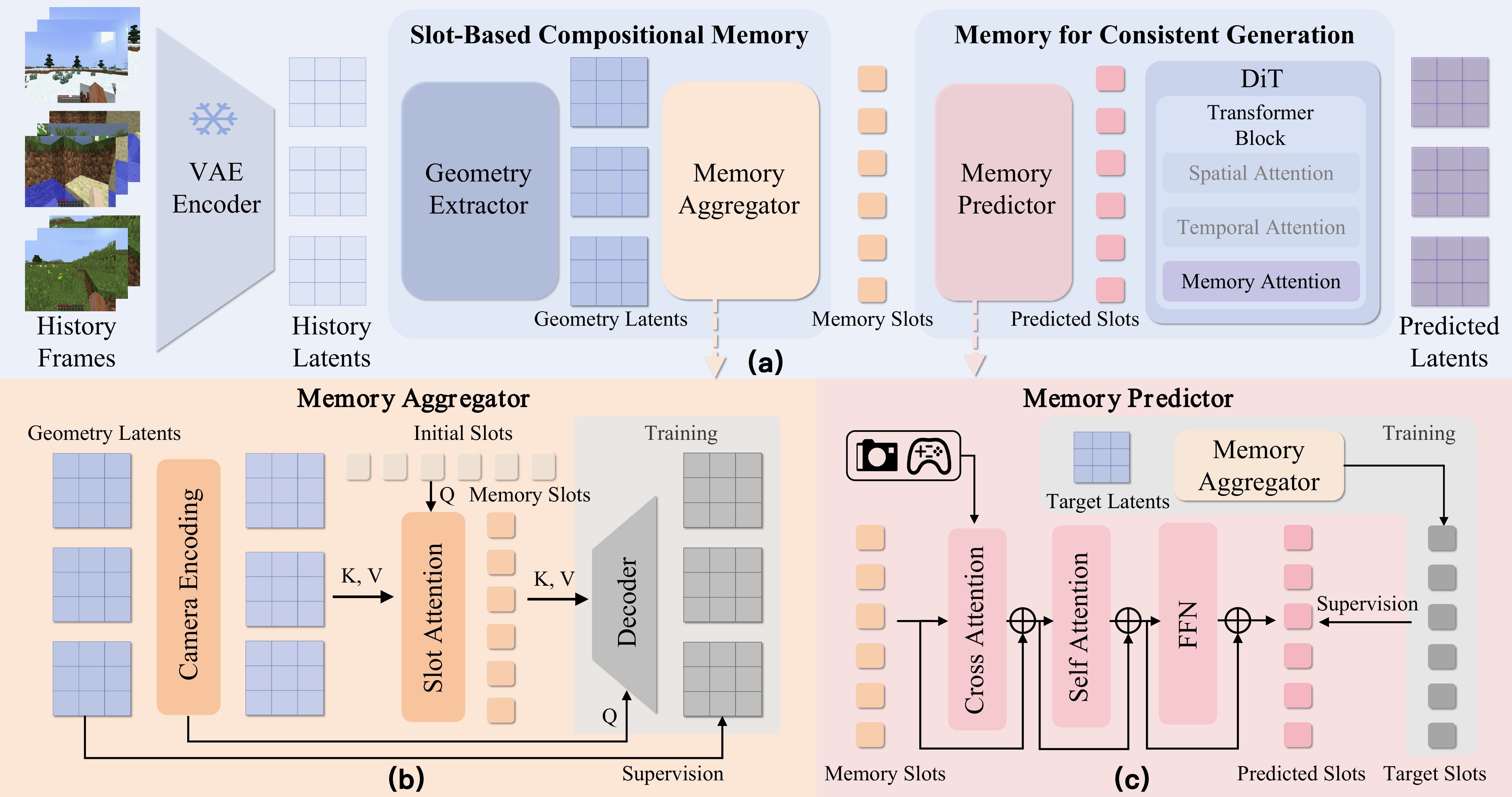}
  \vspace{-1.5em}
  \caption{\textbf{Overview of COMET.}
  \textbf{(a)} COMET organizes historical geometric features into compositional memories and predicts target-conditioned slots to guide consistent video generation.
  \textbf{(b)} The Memory Aggregator constructs compositional memories through Slot Attention, with auxiliary feature reconstruction to preserve regional geometric structures.
  \textbf{(c)} The Memory Predictor incorporates action and camera conditions to predict target-view slots, supervised by slots extracted from ground-truth target frames during training.
}
  \label{fig:method}
  \vspace{-1.0em}
\end{figure*}

We propose COMET: Compositional Memory for Temporally Consistent World Models, a framework that organizes historical scene structures into compositional memories and predicts target-conditioned slots to guide consistent world generation, as illustrated in Fig.~\ref{fig:method}(a).
Section~\ref{sec:preliminaries} reviews the preliminaries.
Section~\ref{sec:representation} presents our core design for constructing slot-based compositional memories to capture the geometric structures of scene components.
Building upon these memories, Section~\ref{sec:conditioning} describes how we leverage compositional memories to guide video generation.
Finally, Section~\ref{sec:training} details the training and inference procedures.

\subsection{Preliminaries}
\label{sec:preliminaries}

\paragraph{Autoregressive Video Diffusion Models.}
Autoregressive video diffusion models generate a video sequence $\mathbf{X}^{1:T}=\{\mathbf{x}_1,\ldots,\mathbf{x}_T\}$ by predicting future frames conditioned on past observations~\cite{wu2023ar,kondratyuk2312videopoet,chen2024diffusion}.
We assign an independent noise level $k_t$ to each frame $\mathbf{x}_t$ following Diffusion Forcing (DF)~\cite{chen2024diffusion}.
We model the reverse diffusion process as:
\begin{equation}
p_{\theta}(\mathbf{x}_t^{k_t-1}\mid\mathbf{x}_t^{k_t})
=
\mathcal{N}\!\left(
\mathbf{x}_t^{k_t-1};
\mu_{\theta}(\mathbf{x}_t^{k_t},k_t),
\sigma_{k_t}^{2}\mathbf{I}
\right),
\label{eq:df}
\end{equation}
where $\mathbf{x}_t^{k_t}$ denotes frame $t$ at noise level $k_t$.
DF provides a simple yet effective approach to autoregressive video generation by flexibly combining clean context frames and noisy target frames within a sequence.
% For autoregressive generation, the model progressively denoises new frames while keeping past observations clean or lightly noised as context.

\paragraph{Interactive Game World Models.}
Interactive game world models generate visual observations $\mathbf{X}^{1:T}$ conditioned on various action modalities $\mathcal{A}^{1:T}=\{\mathbf{a}_1,\ldots,\mathbf{a}_T\}$, including movement,
viewpoint control, and event triggers\cite{deepmind2024genie,decart2024oasis,xiao2026worldmem}.
These actions directly influence both regional composition changes and global scene evolution.

\subsection{Slot-Based Compositional Memory}
\label{sec:representation}

We adopt the Diffusion Transformer (DiT) architecture~\cite{peebles2023scalable} for video generation and DF~\cite{chen2024diffusion} for autoregressive generation, following prior work~\cite{xiao2026worldmem,huang2025memory}.
To build structured memories for the scene, we organize geometric features into a set of slots to preserve the scene's spatial composition.
% We organize geometric features into a compact set of slots to store the structures of different scene regions as compositional memories for generation.

\paragraph{Geometry
Extractor.}
To make regional memories geometrically structured, we utilize a geometry extractor before compositional memory construction with the capability to provide features for each view and each spatial region.
Following prior work~\cite{wei2026geometry}, we learn geometric features through camera-conditioned queries.
However, our geometry encoder operates directly on VAE latents to integrate information across reference views while preserving each view's native spatial grid to retain fine-grained regional geometric information, producing multi-view geometric features $\mathbf G$.
To capture spatial structure and viewing geometry, we further incorporate spatial and camera conditioning into geometry encoding.
During training, a geometric head queries the dense representation using target and reference camera rays to predict intermediate features from several key layers~\cite{zhang2026emergent,kwak2026projected,guedon2026surflo} of a frozen VGGT teacher~\cite{wang2025vggt}. At inference, we retain only the geometry extractor to provide geometry latents for memory aggregator, while discarding the auxiliary VGGT and the geometric head.

\vspace{-1em}

\paragraph{Memory Aggregator.}
To construct compositional memories, we aggregate  geometry latents across reference views into slots representing different spatial regions, as illustrated in Fig.~\ref{fig:method}(b). To achieve it, we build on Slot Attention~\cite{locatello2020object} for its effectiveness in grouping visual features into compositional scene representations without segmentation supervision~\cite{seitzer2022bridging,singh2022simple}.
% To organize scene components according to regional spatial structure, we explicitly incorporate camera and positional conditions into slot aggregation.
% We augment each geometric feature $\mathbf{g}_{ij}$ with its corresponding Pl\"ucker ray $\mathbf{r}_{ij}$, 2D coordinate $\mathbf{u}_j$, and view-index embedding $\mathbf{e}_i$, and denote the resulting features across all reference views as $\widetilde{\mathbf{G}}$.
To organize scene components according to regional spatial structure, we augment geometric features $\mathbf G$ with camera encodings and denote the resulting multi-view features as $\widetilde{\mathbf{G}}$.
To consolidate regional geometric information from different observations into shared scene components, we jointly aggregate these features into a fixed set of $K$ memory slots initialized with learnable vectors $\mathbf{M}_0$:
\begin{equation}
\begin{gathered}
\mathbf{Q}=p_q(\mathbf{M}_0),\quad
\mathbf{K}=p_k(\widetilde{\mathbf{G}}),\quad
\mathbf{V}=p_v(\widetilde{\mathbf{G}}),\\
\mathbf{M}
=
\operatorname{SlotAttn}\!\left(
\mathbf{Q},\mathbf{K},\mathbf{V}
\right).
\end{gathered}
\label{eq:memory}
\end{equation}
where $p_q$, $p_k$, and $p_v$ denote learnable projections. Slot Attention iteratively refines the initialized slots to produce the compositional memories $\mathbf{M}$.

% \paragraph{Compositional Feature Reconstruction.}
To preserve fine-grained regional geometry in compact memories, we introduce an auxiliary feature reconstruction objective during training.
Specifically, for each spatial position, we construct a query from the corresponding camera encoding and apply cross-attention over $\mathbf{M}$ to reconstruct geometric features.
We supervise the reconstruction using the corresponding geometric features produced by the Geometry Extractor.
We train the memory aggregator and auxiliary decoder primarily on multi-view subsets of historical geometric features to encourage the slots to consolidate geometric structures across observations.
Additionally, we incorporate single-view samples to enable the memory aggregator to extract single-view slots, which can serve as supervision targets for the Memory Predictor in Section~\ref{sec:conditioning}.
At inference, we discard the auxiliary decoder and retain the memory aggregator for memory construction.

% To ensure that compact regional memories encode fine-grained geometric information, we use an auxiliary decoder to reconstruct the dense geometric features of the reference views from the memory slots.
% For each spatial position, we construct a query from the corresponding camera encoding and apply cross-attention over $\mathbf{M}$ to reconstruct geometric features.
% During training, we optimize the slot encoder and auxiliary decoder to recover geometric features from different scene regions. We train with both single-view and multiview feature subsets to support joint regional decomposition across reference views and slot extraction from individual target frames. These target-view slots provide supervision for the subsequent memory querying module. During inference, we discard the auxiliary decoder and retain the slot encoder for memory construction.

\subsection{Memory for Consistent Generation}
\label{sec:conditioning}

\paragraph{Memory
Predictor.}
% \noindent\textbf{Target-Conditioned Slot Prediction.}
To predict target slots from historical memories, we introduce a memory
predictor, as illustrated in Fig.~\ref{fig:method}(c). To leverage historical scene structures as a prior for target-view prediction, we initialize the target slot states with the compositional memory $\mathbf{M}$.
% Based on these initialized slots, we then incorporate the action sequence $\mathbf{U}_t$ and target camera condition $\mathbf{R}_t$ through cross-attention.
The action sequence $\mathbf{U}_t$ is encoded as temporally ordered tokens, while the target camera condition $\mathbf{R}_t$ is represented by spatial Plücker ray tokens.
Starting from the initialized slots, we sequentially apply cross-attention to action and camera ray tokens.
The conditioned representations are formulated as:
\begin{equation}
\begin{gathered}
\mathbf{Q}_t = f_q(\mathbf{M}, \mathbf{U}_t),\quad
\mathbf{K}_t = f_k(\mathbf{R}_t),\quad
\mathbf{V}_t = f_v(\mathbf{R}_t),\\
\mathbf{H}_t = \mathbf{Q}_t +
\operatorname{CA}\!\left(
\mathbf{Q}_t, \mathbf{K}_t, \mathbf{V}_t
\right).
\end{gathered}
\label{eq:query}
\end{equation}
% \begin{equation}
% \begin{gathered}
% \mathbf{Q}_t = f_q(\mathbf{M},\mathbf{U}_t),\quad
% \mathbf{K}_t = f_k(\mathbf{R}_t),\quad
% \mathbf{V}_t = f_v(\mathbf{R}_t),\\
% \mathbf{S}_t
% =\mathbf{M} +
% \operatorname{FFN}\!\left(
% \operatorname{SA}\!\left(
% \operatorname{CA}
% (\mathbf{Q}_t,\mathbf{K}_t,\mathbf{V}_t)
% \right)
% \right).
% \end{gathered}
% \label{eq:query}
% \end{equation}
where $f_q$ incorporates action information into historical memory through cross-attention, while $f_k$ and $f_v$ project the target camera condition into keys and values.
We then employ self-attention to model inter-slot dependencies, followed by a feed-forward network (FFN) to produce the predicted target slots $\mathbf{S}_t$, which guide subsequent video generation.
During training, we extract single-view slots from ground-truth target frames using the frozen Memory Aggregator to supervise the predicted slots.

\paragraph{Region-Balanced Video Generation.}
To leverage the predicted target slots $\mathbf{S}_t$ for video generation, we introduce a memory attention module into the DiT backbone.
We adopt spatial and temporal attention modules following prior work~\cite{xiao2026worldmem,huang2025memory}, and place memory attention after them in each DiT block.
To balance the contributions of different memory components during generation, we introduce a region-balanced denoising loss based on the memory attention weights.
Let $e_p$ denote the velocity prediction error at spatial location $p$, and $\bar w_{pk}$ denote the detached weight between location $p$ and Slot $k$, averaged across attention heads. We normalize each Slot's prediction error by its attention mass and average over active Slots. The objective is formulated as:
\begin{equation}
    \mathcal L
    =
    \mathbb E
    \left[
        \frac{1}{|\mathcal K|}
        \sum_{k\in\mathcal K}
        \frac{
            \sum_{p=1}^{N}\bar w_{pk}e_p
        }{
            \max\left(
                \sum_{p=1}^{N}\bar w_{pk},
                \varepsilon
            \right)
        }
    \right],
    \label{eq:loss}
\end{equation}
where $\rho$ excludes inactive Slots to avoid interference, $\mathcal K$ denotes the set of active Slots whose total attention mass exceeds $\rho N/K$, with $N$ spatial tokens and $K$ Slots.
The constant $\varepsilon$ ensures numerical stability.
This formulation mitigates the dominance of large regions in the optimization by balancing the contributions of different memory components, thereby promoting local details and overall consistency.

\begin{table*}[t]
    \centering
    \caption{
    Quantitative comparison of long-horizon generation on Minecraft~\cite{fan2022minedojo}
across different sequence lengths.
    }
    \vspace{-1em}
    \label{tab:minecraft_800_1100_all}
    \resizebox{\textwidth}{!}{
    \begin{tabular}{lccccc|ccccc}
        \toprule

        & \multicolumn{5}{c|}{800 Frames}
        & \multicolumn{5}{c}{900 Frames} \\

        \cmidrule(lr){2-6}
        \cmidrule(lr){7-11}

        Method
        & MSE $\downarrow$
        & PSNR $\uparrow$
        & SSIM $\uparrow$
        & LPIPS $\downarrow$
        & FID $\downarrow$
        & MSE $\downarrow$
        & PSNR $\uparrow$
        & SSIM $\uparrow$
        & LPIPS $\downarrow$
        & FID $\downarrow$ \\

        \midrule

        Oasis~\cite{decart2024oasis}
        & 0.056577 & 15.8924 & 0.635911 & 0.387083 & 64.7094
        & 0.081893 & 14.0028 & 0.580246 & 0.456629 & 80.1622 \\

        DF~\cite{chen2024diffusion}
        & 0.032390 & 20.6274 & 0.666314 & 0.269549 & 26.4232
        & 0.052038 & 18.0985 & 0.636501 & 0.371873 & 53.2882 \\

        WorldMem~\cite{xiao2026worldmem}
        & 0.021972 & 23.3170 & 0.674675 & 0.197210 & 14.0955
        & 0.038993 & 21.4384 & 0.662246 & 0.283475 & 31.2496 \\

        GIM-World~\cite{wei2026geometry}
        & 0.049894 & 16.3642 & 0.673189 & 0.319241 & 47.3547
        & 0.056076 & 15.7387 & 0.662775 & 0.343013 & 49.6701 \\

        Ours
        & \textbf{0.016218} & \textbf{24.5593} & \textbf{0.729744}
        & \textbf{0.164608} & \textbf{11.5045}
        & \textbf{0.030921} & \textbf{22.5463} & \textbf{0.690572}
        & \textbf{0.250701} & \textbf{23.0203} \\

        \midrule

        & \multicolumn{5}{c|}{1000 Frames}
        & \multicolumn{5}{c}{1100 Frames} \\

        \cmidrule(lr){2-6}
        \cmidrule(lr){7-11}

        Method
        & MSE $\downarrow$
        & PSNR $\uparrow$
        & SSIM $\uparrow$
        & LPIPS $\downarrow$
        & FID $\downarrow$
        & MSE $\downarrow$
        & PSNR $\uparrow$
        & SSIM $\uparrow$
        & LPIPS $\downarrow$
        & FID $\downarrow$ \\

        \midrule

        Oasis~\cite{decart2024oasis}
        & 0.101283 & 12.9135 & 0.553634 & 0.502462 & 85.1902
        & 0.115555 & 12.2083 & 0.530631 & 0.534958 & 89.4049 \\

        DF~\cite{chen2024diffusion}
        & 0.073322 & 15.9516 & 0.569813 & 0.459329 & 82.2106
        & 0.098993 & 14.3101 & 0.505821 & 0.530443 & 105.0884 \\

        WorldMem~\cite{xiao2026worldmem}
        & 0.052424 & 19.6352 & 0.638756 & 0.346035 & 51.7514
        & 0.063376 & 18.2818 & 0.604400 & 0.396166 & 70.2994 \\

        GIM-World~\cite{wei2026geometry}
        & 0.058499 & 15.4183 & 0.657458 & 0.352929 & 51.3397
        & 0.060684 & 15.1434 & 0.635149 & 0.363353 & 52.7020 \\

        Ours
        & \textbf{0.040180} & \textbf{21.1842} & \textbf{0.664285}
        & \textbf{0.301139} & \textbf{35.7916}
        & \textbf{0.051893} & \textbf{19.9090} & \textbf{0.651473}
        & \textbf{0.346348} & \textbf{48.8311} \\

        \bottomrule
    \end{tabular}
    }
    \vspace{-1em}
\end{table*}

\subsection{Training and Inference}
\label{sec:training}

To improve local fidelity and long-horizon consistency through compositional memory, we train COMET in four stages.
We establish geometry-aware representations by optimizing the geometry extractor and auxiliary prediction heads through geometric feature alignment, following prior work~\cite{wei2026geometry}.
To organize these features into compositional scene memories, we train the memory aggregator and reconstruction decoder through feature reconstruction, supervised by the similarity between reconstructed and corresponding geometric features.
Based on the learned memories, we train the memory predictor using supervision based on the similarity between predicted target slots and those extracted directly from ground-truth target frames.
The predicted target slots then guide the DiT backbone in the final stage, where we train it using the region-balanced denoising loss (Eq.~\ref{eq:loss}).

% To improve local fidelity and long-horizon consistency through compositional memory, we train COMET in four stages.
% We establish geometry-aware representations by optimizing the geometry encoder and auxiliary prediction heads through geometry feature alignment.
% To organize these features into compositional scene memories, we train the memory encoder and reconstruction decoder through Slot reconstruction.
% Based on the learned memories, we train the memory encoder and conditioned slot prediction module using ground-truth target Slot supervision to predict target-view memory.
% The predicted target memory then serves as conditioning information for the final stage, where we train the memory attention to guide the DiT denoising process.

% During inference, the geometry encoder extracts geometric features from historical observations, which are subsequently aggregated into compositional memory by the Slot-based memory encoder.
% Based on this memory, the conditioned slot prediction module predicts target slots using the action sequence and target camera condition.
% The predicted slots are then incorporated into the DiT backbone through memory attention to guide the denoising process, enabling spatially consistent video generation.

During inference, the geometry extractor extracts geometric features from the VAE latents of historical observations, which are subsequently aggregated into compositional memory $\mathbf{M}$ by the memory aggregator.
Based on this memory, the memory predictor produces target slots $\mathbf{S}_t$ conditioned on the action sequence and target camera condition.
These predicted slots guide the DiT denoising process through memory attention, enabling spatially consistent video generation, as illustrated in Fig.~\ref{fig:method}(a).

\section{Experiments}
\label{sec:exps}

\subsection{Implementation Details}
\label{sec:implementation}

All experiments are conducted on NVIDIA H100 GPUs using 16-bit mixed precision and NCCL-based multi-GPU distributed data parallelism (DDP).
The compositional memory consists of 16 slots, each with dimension 512, and Slot Attention~\cite{locatello2020object} is iterated three times. For Minecraft~\cite{fan2022minedojo}, we use Oasis~\cite{decart2024oasis} as the base model and inject memory into the DiT~\cite{peebles2023scalable} backbone through residual cross-attention, following prior work~\cite{xiao2026worldmem}. We use 20 diffusion sampling steps and set the active-slot mass ratio to $\rho=0.25$. For RealEstate10K~\cite{zhou2018stereo}, we adopt a pose-conditioned DFoT U-ViT3D backbone~\cite{song2025history} and use 50 diffusion sampling steps.

\begin{figure}[t]
    \centering
    \includegraphics[width=0.47\textwidth]{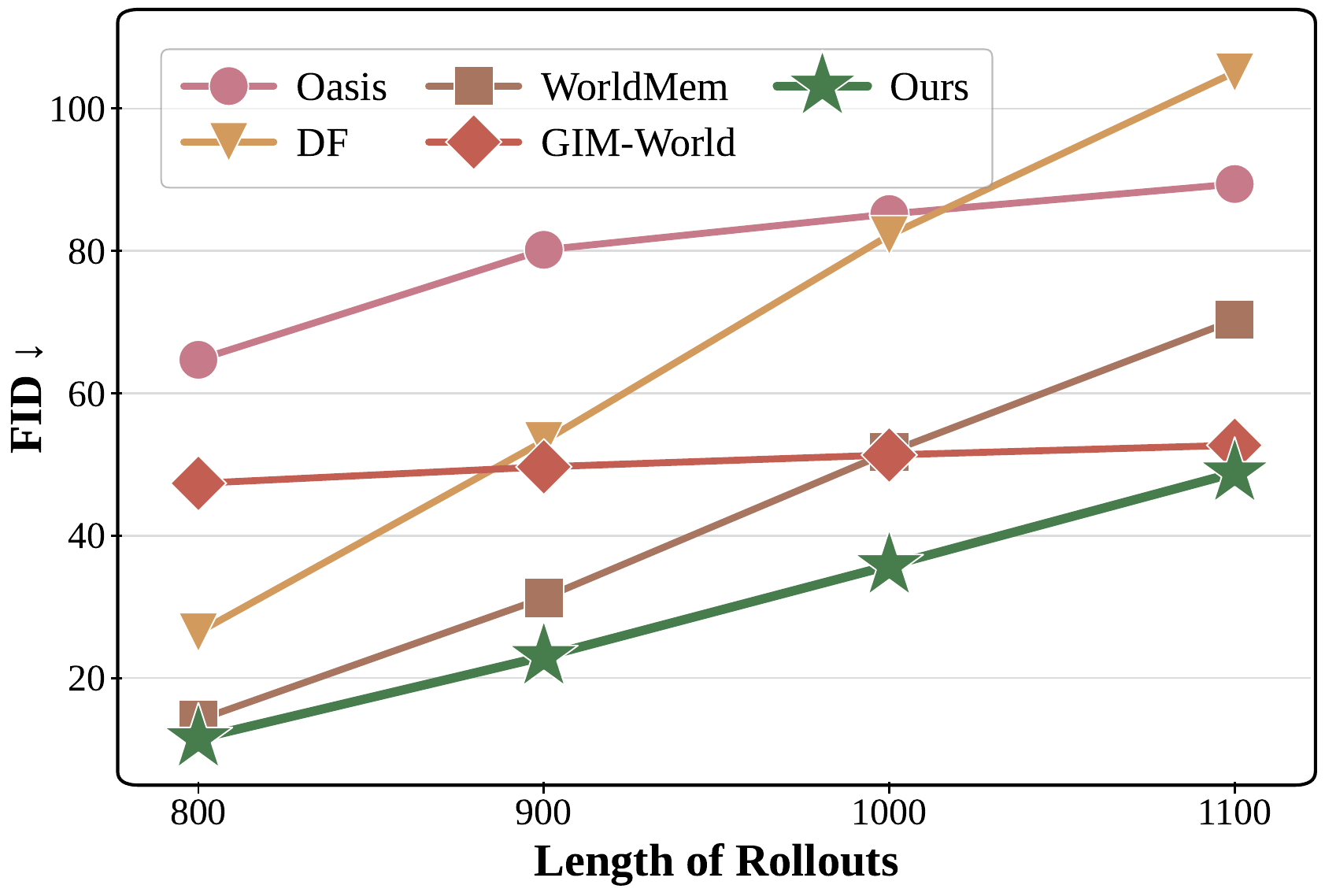}
    \vspace{-0.8em}
    \caption{Quantitative comparison of FID on Minecraft across various rollout lengths.
    COMET consistently maintains better generation quality than the baselines as rollout length increases.}
    \vspace{-1em}
    \label{fig:fid_rollout}
\end{figure}

\begin{figure*}[t]
    \centering
    \vspace{-1em}
    \includegraphics[width=\textwidth]{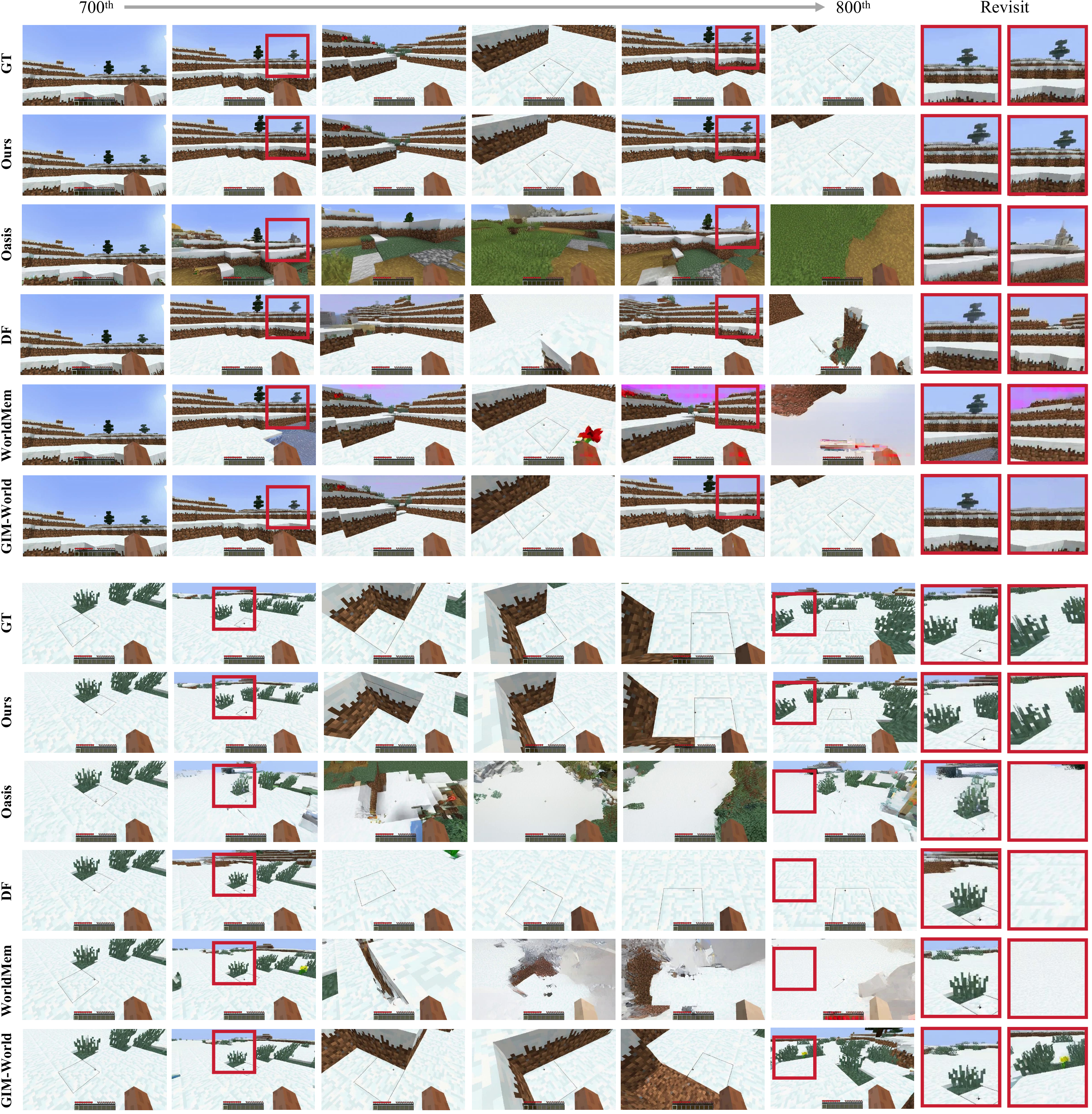}
    \vspace{-1.5em}
    \caption{Qualitative comparison of long-horizon video generation on Minecraft~\cite{fan2022minedojo}.
    We compare COMET with representative baselines across long-horizon sequences involving scene revisits.
    Red boxes highlight revisited scene regions across different viewpoints. While baseline methods suffer from geometric distortions, missing scene details, and accumulated visual artifacts, COMET better preserves scene geometry and local appearance, maintaining spatial consistency even after extensive camera movement and scene revisiting.
    % Red boxes highlight revisited scene regions. COMET better preserves scene geometry and local details, maintaining spatial consistency across revisits.
    }
    \vspace{-1em}
    \label{fig:minecraft_vis}
\end{figure*}

\begin{figure*}[t]
    \centering
    \includegraphics[width=\textwidth]{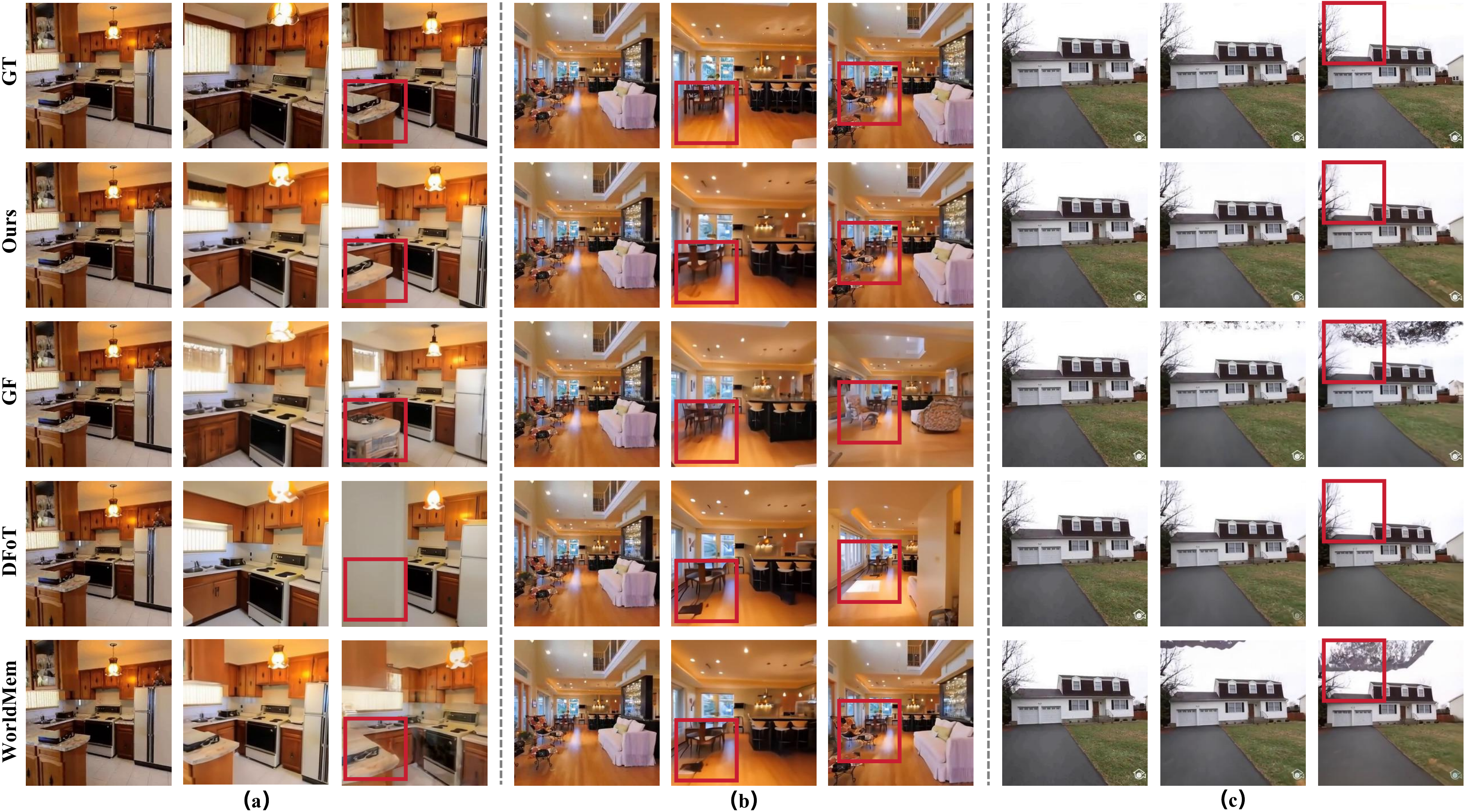}
    \vspace{-2em}
    \caption{
    Qualitative comparison of long-horizon generation on RealEstate10K~\cite{zhou2018stereo}. Red boxes highlight key regions for comparison with baselines. COMET better preserves scene geometry across different viewpoints, maintaining temporal consistency.
    }
    \vspace{-1em}
    \label{fig:realestate_vis}
\end{figure*}

\subsection{Results on the Minecraft Benchmark}
\label{sec:minecraft}

\paragraph{Baselines.}
We compare COMET with Diffusion Forcing (DF)~\cite{chen2024diffusion}, Oasis 500M~\cite{decart2024oasis}, WorldMem~\cite{xiao2026worldmem}, and GIM-World~\cite{wei2026geometry}, which together span representative approaches in general video generation, interactive game-world modeling, memory-augmented world modeling, and geometry-aware world modeling.
To ensure a fair comparison, we adapt several baselines to our experimental setting. For DF, actions are injected into the denoising blocks by adding action embeddings, following~\cite{xiao2026worldmem}. We also adapt GIM-World to the Minecraft dataset and evaluate it under the same protocol.

\paragraph{Metrics.}
We evaluate model performance using established video quality metrics. We measure pixel-level fidelity with Mean Squared Error (MSE) and Peak Signal-to-Noise Ratio (PSNR), perceptual similarity with Learned Perceptual Image Patch Similarity (LPIPS)~\cite{zhang2018unreasonable}, structural similarity with Structural Similarity Index Measure (SSIM)~\cite{wang2004image}, and distributional realism with Fr\'echet Inception Distance (FID)~\cite{heusel2017gans}. Together, these metrics assess both the visual fidelity and perceptual quality of the generated sequences.
We use the same evaluation protocol, following the configurations of WorldMem~\cite{xiao2026worldmem}, and further evaluate autoregressive generation conditioned on 700 historical frames, with rollout endpoints ranging from 800 to 1,100 frames.

\vspace{-1em}
\paragraph{Results.}
Table~\ref{tab:minecraft_800_1100_all} and Fig.~\ref{fig:minecraft_vis} present quantitative and qualitative comparisons on Minecraft.
% COMET consistently outperforms all baselines across the evaluated metrics and rollout lengths, demonstrating robust generation quality over long horizons.
Fig.~\ref{fig:fid_rollout} further illustrates the performance trends as rollout length increases.
Oasis, DF, and WorldMem show noticeable deterioration.
GIM-World exhibits a more gradual degradation but remains less competitive in overall generation quality.
In contrast, COMET maintains favorable generation quality over extended sequences.
% Fig.~\ref{fig:fid_rollout} further illustrates FID trends as rollout length increases, with COMET maintaining favorable generation quality over extended sequences.
To examine consistency across successive views and memory retention in revisited regions, we visualize temporally ordered frames under changing viewpoints.
As shown in Fig.~\ref{fig:minecraft_vis}, Oasis exhibits scene drift from snowy environments to inconsistent terrain, reflecting its reliance on short-term context.
DF shows geometric distortions and missing details, suggesting limited long-range spatial retention.
WorldMem improves scene retention but still exhibits visual artifacts and appearance drift, potentially related to limited geometric modeling.
GIM-World preserves broader geometry but loses fine-grained details during revisits, highlighting the importance of organizing and utilizing geometric information.
In contrast, COMET better preserves scene structures and local appearance across successive views and revisits.
These results support the effectiveness of compositional memory in maintaining spatial consistency over long horizons.

\subsection{Results on RealEstate10K}
\label{sec:realestate}

\paragraph{Baselines.}
We compare COMET with three baselines: DFoT~\cite{song2025history}, Geometry Forcing~\cite{wu2026geometry}, and WorldMem~\cite{xiao2026worldmem}, representing autoregressive video prediction, geometry-aware generation, and memory-conditioned generation, respectively.
For the real-world setting, we instantiate WorldMem on top of the DFoT backbone and incorporate its history-memory module for retrieving past observations during target-view generation. 
All methods  are evaluated under the same prescribed camera trajectory and image resolution.

\begin{table}[t]
    \centering
    \caption{
    Quantitative comparison of long-horizon generation on RealEstate10K~\cite{zhou2018stereo} under the out-and-back evaluation protocol~\cite{xiao2026worldmem,wu2026video,zhao2026spatia}.
    Metrics are reported for the full trajectory (Full) and revisit segment (Revisit) to assess spatial consistency.
    % Metrics are reported for the full trajectory (Full) and revisit segment (Revisit) to assess generation quality and spatial consistency.
    }
    \vspace{-0.5em}
    \label{tab:realestate_selected}
    \resizebox{\columnwidth}{!}{
    \begin{tabular}{llccc}
        \toprule
        Interval
        & Method
        & LPIPS $\downarrow$
        & PSNR $\uparrow$
        & SSIM $\uparrow$ \\
        \midrule
        \multirow{4}{*}{Full}
        & DFoT~\cite{song2025history}
        & 0.4116 & 14.92 & 0.5359 \\
        & GF~\cite{wu2026geometry}
        & 0.4056 & 15.19 & 0.5165 \\
        & WorldMem~\cite{xiao2026worldmem}
        & 0.3047 & 17.58 & 0.6356 \\
        & Ours
        & \textbf{0.2884} & \textbf{18.25} & \textbf{0.6681} \\
        \midrule
        \multirow{4}{*}{Revisit}
        & DFoT~\cite{song2025history}
        & 0.4944 & 13.55 & 0.4572 \\
        & GF~\cite{wu2026geometry}
        & 0.4743 & 14.14 & 0.4517 \\
        & WorldMem~\cite{xiao2026worldmem}
        & 0.2940 & 17.79 & 0.6514 \\
        & Ours
        & \textbf{0.2776} & \textbf{18.47} & \textbf{0.6841} \\
        \bottomrule
    \end{tabular}
    }
    \vspace{-1em}
\end{table}

\vspace{-1em}

\paragraph{Metrics.}
To evaluate prediction quality and consistency under camera revisits, we construct an out-and-back trajectory by sampling 30 views at a stride of four frames and concatenating them with their reversed order, following prior works~\cite{xiao2026worldmem,wu2026video,zhao2026spatia}.
The first four RGB frames are provided as context, and the remaining frames are generated under the prescribed camera poses. 
We report LPIPS~\cite{zhang2018unreasonable}, PSNR, and SSIM~\cite{wang2004image} over the full trajectory and the final 30-frame revisit segment. 
All metrics are computed against preprocessed RGB ground truth at a resolution of $256\times256$.

% \vspace{-1em}

\paragraph{Results.}
The comparison in Table~\ref{tab:realestate_selected} demonstrates the effectiveness of our compositional memory. 
Compared with DFoT, Geometry Forcing provides only modest improvements in LPIPS and PSNR while achieving lower SSIM, suggesting that geometry-aware feature alignment alone is insufficient to alleviate long-horizon scene inconsistency. 
WorldMem yields a clear improvement by incorporating historical memory; however, as shown in Fig.~\ref{fig:realestate_vis}, its generations may still exhibit blurring, artifacts, and appearance inconsistencies when revisiting previously observed views. 
In contrast, COMET consistently outperforms all baselines across both evaluation intervals. 
These results indicate that COMET learns to organize and utilize geometry structures according to the target view, thereby preserving global scene consistency throughout the trajectory. 
The strong performance on RealEstate10K further demonstrates the generalization and robustness of our method in realistic scenes.

\begin{table}[t]
    \centering
    \caption{
Component ablation of COMET on Minecraft.
``+ Geo.'' and ``+ Comp.'' denote the baseline augmented with geometry prediction and our compositional memory, respectively.
``Full'' further incorporates the region-balanced denoising loss.
}
    \label{tab:component_ablation}
    \vspace{-8pt}
    \resizebox{0.48\textwidth}{!}{
    \begin{tabular}{lccccc}
        \toprule
        Variant
        & MSE $\downarrow$
        & PSNR $\uparrow$
        & LPIPS $\downarrow$
        & SSIM $\uparrow$
        & FID $\downarrow$ \\
        \midrule
        Baseline
        & 0.021972 & 23.3170 & 0.197210 & 0.674675 & 14.0955 \\
        + Geo.
        & 0.021977 & 23.3624 & 0.184337 & 0.693170 & 13.8368 \\
        + Comp.
        & 0.022737 & 23.2025 & 0.188457 & 0.681032 & 14.5790 \\
        + Geo. + Comp.
        & 0.017055	& 24.4246	&  0.173507	& 0.718207	& 12.2601 \\
        Full
        & \textbf{0.016218}
        & \textbf{24.5593}
        & \textbf{0.164608}
        & \textbf{0.729744}
        & \textbf{11.5045} \\
        \bottomrule
    \end{tabular}
    }
\end{table}

\begin{table}[t]
    \centering
    \caption{
    Ablation of the coefficient $\rho$ in the compositional memory.
    }
    \label{tab:rho_ablation}
    \vspace{-8pt}
    \resizebox{0.48\textwidth}{!}{
    \begin{tabular}{lccccc}
        \toprule
        $\rho$
        & MSE $\downarrow$
        & PSNR $\uparrow$
        & LPIPS $\downarrow$
        & SSIM $\uparrow$
        & FID $\downarrow$ \\
        \midrule
        0
        & 0.016613
        & 24.5054
        & 0.166931
        & 0.722557
        & 12.1133 \\
        0.25
        & 0.016218
        & 24.5593
        & 0.164608
        & 0.729744
        & 11.5045 \\
        0.5
        & 0.016680
        & 24.5167
        & 0.165914
        & 0.727757
        & 12.0080 \\
        \bottomrule
    \end{tabular}
    }
    \vspace{-1em}
\end{table}

\subsection{Ablation Studies}
\label{sec:ablations}

\paragraph{Component Effectiveness.}
Table~\ref{tab:component_ablation} evaluates the contributions of the key components in COMET.
We adopt WorldMem~\cite{xiao2026worldmem} as the baseline.
To distinguish our approach from conventional geometry prediction, we implement a geometry prediction baseline by applying geometric feature alignment to VAE latents without compositional memory.
We also construct compositional memory directly from VAE latents to assess its effectiveness without geometric feature learning.
Both variants yield mixed improvements across metrics, with some even degrading compared to the baseline.
In contrast, constructing compositional memory from learned geometric features substantially improves overall performance, demonstrating the importance of organizing and utilizing geometric information rather than merely predicting it.
Further incorporating the region-balanced denoising loss encourages more effective learning of local details, yielding additional improvements.
Overall, these results validate the effectiveness of our geometry-aware compositional memory (Sec.~\ref{sec:representation}) and region-balanced denoising loss (Sec.~\ref{sec:conditioning}) for spatially consistent generation.
% Table~\ref{tab:component_ablation} evaluates the individual contributions of geometry features and compositional memory in COMET. 
% Geometry features provide spatial cues for characterizing the scene structure, while compositional memory organizes historical features into structured and retrievable scene components. 
% Without geometry features, the memory representation lacks explicit spatial structure and produces more errors under viewpoint changes. 
% Without compositional memory, the model fails to effectively organize and utilize geometry features, thereby weakening long-horizon consistency. 
% The full design combines geometry features with structured memory representations, demonstrating the effectiveness of both modules in COMET for consistent long-horizon scene reconstruction.

% \vspace{-0.5em}

\paragraph{Effect of the Coefficient $\rho$.}
Table~\ref{tab:rho_ablation} examines the sensitivity of COMET to the coefficient $\rho$. 
The reported metrics vary only modestly across the evaluated settings. 
Increasing $\rho$ places greater emphasis on more active slots rather than treating all slots equally, while an excessively large $\rho$ may overlook some fine-grained spatial details.
% Increasing $\rho$ assigns greater attention to more active slots instead of distributing attention uniformly across all slots, leading to improved performance compared with $\rho=0$. 
We use $\rho=0.25$ as the default setting in all experiments.

% \vspace{-0.5em}

\begin{figure}[t]
    \centering
    \includegraphics[width=0.47\textwidth]{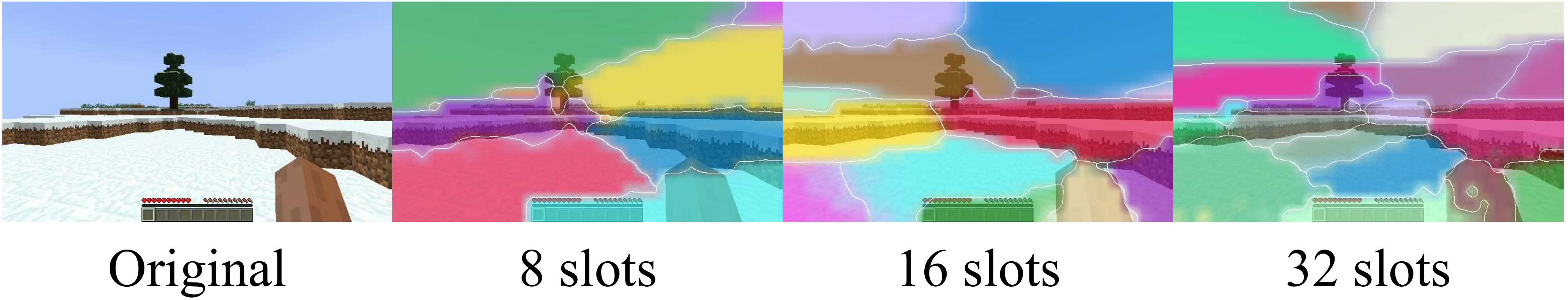}
    \vspace{-0.5em}
    \caption{
    Comparison across different slot counts.
    Different colors indicate distinct spatial components assigned to memory slots.
    }
    % \vspace{-2em}
    \label{fig:slot_vis}
\end{figure}

\paragraph{Slot Capacity.}
Table~\ref{tab:slot_ablation} compares three different slot counts, $K\in\{8,16,32\}$, used in the compositional memory. 
The metrics vary within a narrow range, with both 8 and 32 slots showing slight degradation relative to the 16-slot configuration. 
As visualized in Fig.~\ref{fig:slot_vis}, fewer slots tend to merge distinct scene structures into
coarse components, while excessive slots may fragment
coherent regions.
We therefore use 16 slots as the default configuration.

\begin{table}[t]
    \centering
    \caption{Ablation of the slot count $K$ in the compositional memory.
  }
    \label{tab:slot_ablation}
    \vspace{-8pt}
    \resizebox{0.48\textwidth}{!}{
    \begin{tabular}{lccccc}
        \toprule
        Slots
        & MSE $\downarrow$
        & PSNR $\uparrow$
        & LPIPS $\downarrow$
        & SSIM $\uparrow$
        & FID $\downarrow$ \\
        \midrule
        8
        & 0.019265 & 23.9244 & 0.180172 & 0.722034 & 13.9007 \\
        16
        & \textbf{0.016218}
        & \textbf{24.5593}
        & \textbf{0.164608}
        & \textbf{0.729744}
        & \textbf{11.5045} \\
        32
        & 0.017272 & 24.3712 & 0.170799 & 0.728316 & 12.2873 \\
        \bottomrule
    \end{tabular}
    }
    \vspace{-1em}
\end{table}

\section{Conclusion}
\label{sec:conclusion}

We presented COMET, a compositional memory framework for spatially consistent interactive video world generation. 
COMET organizes geometry-aware features from historical observations into slot-based memories that represent reusable spatial components of a scene. 
Conditioned on the target camera and action sequence, it predicts target-view memories and injects them into the DiT backbone through memory attention, enabling the generator to exploit region-specific geometric cues while maintaining balanced contributions across different scene components. 
Experiments on Minecraft demonstrate that COMET improves local detail fidelity and spatial consistency in both short-term generation and long-horizon revisits. 
Results on RealEstate10K further support the generalization of this memory design from interactive game environments to real-world scenes. 
Overall, our work proposes an effective memory mechanism for video world generation by organizing geometry-aware features into compositional spatial memories and leveraging them to guide generation. 
We hope that this work can make a useful contribution to future efforts to improve spatial consistency in video world models.

\section{LLM Usage Statement}
During the preparation of this manuscript, the authors used ChatGPT (OpenAI) to improve the language, grammar, and readability of the manuscript. The authors reviewed and edited all AI-assisted output and take full responsibility for the accuracy, originality, and integrity of the final manuscript.

% \clearpage
% \setcounter{page}{1}
% \maketitlesupplementary

\section{Implementation Details}

\paragraph{Training Details.}
COMET is trained in four sequential stages: Geometry Extractor for 10K steps, Memory Aggregator for 20K steps, Memory Predictor for 20K steps, and  DiT backbone for 20K steps, using the AdamW optimizer with a learning rate of $2\times10^{-4}$, $\beta=(0.9,0.99)$, and weight decay of 0.002.

\vspace{-1.5em}

\paragraph{Inference Details.}
Algorithm~\ref{alg:comet_inference} summarizes the inference procedure of COMET, including Slot-Based Compositional Memory and Memory for Consistent generation.

\section{Experimental Protocols}

\paragraph{Minecraft.}
We use the MineDojo Minecraft videos~\cite{fan2022minedojo} following prior work~\cite{xiao2026worldmem}, which provide RGB observations, action annotations, and camera poses.
Actions are represented as 25-dimensional vectors.
Videos are indexed at 10 FPS, with the first 100 source frames excluded.
For standard evaluation, the model conditions on 700 observed frames and autoregressively generates the next 100 frames using the supplied actions and ground-truth camera poses.
Longer rollouts follow the same evaluation protocol.
All methods share the same evaluation samples and preprocessing settings.
Reconstruction metrics are computed against VAE-reconstructed reference frames, $D(E(\mathbf{X}))$.

\begin{figure}[t]
    \centering
    \includegraphics[width=0.48\textwidth]{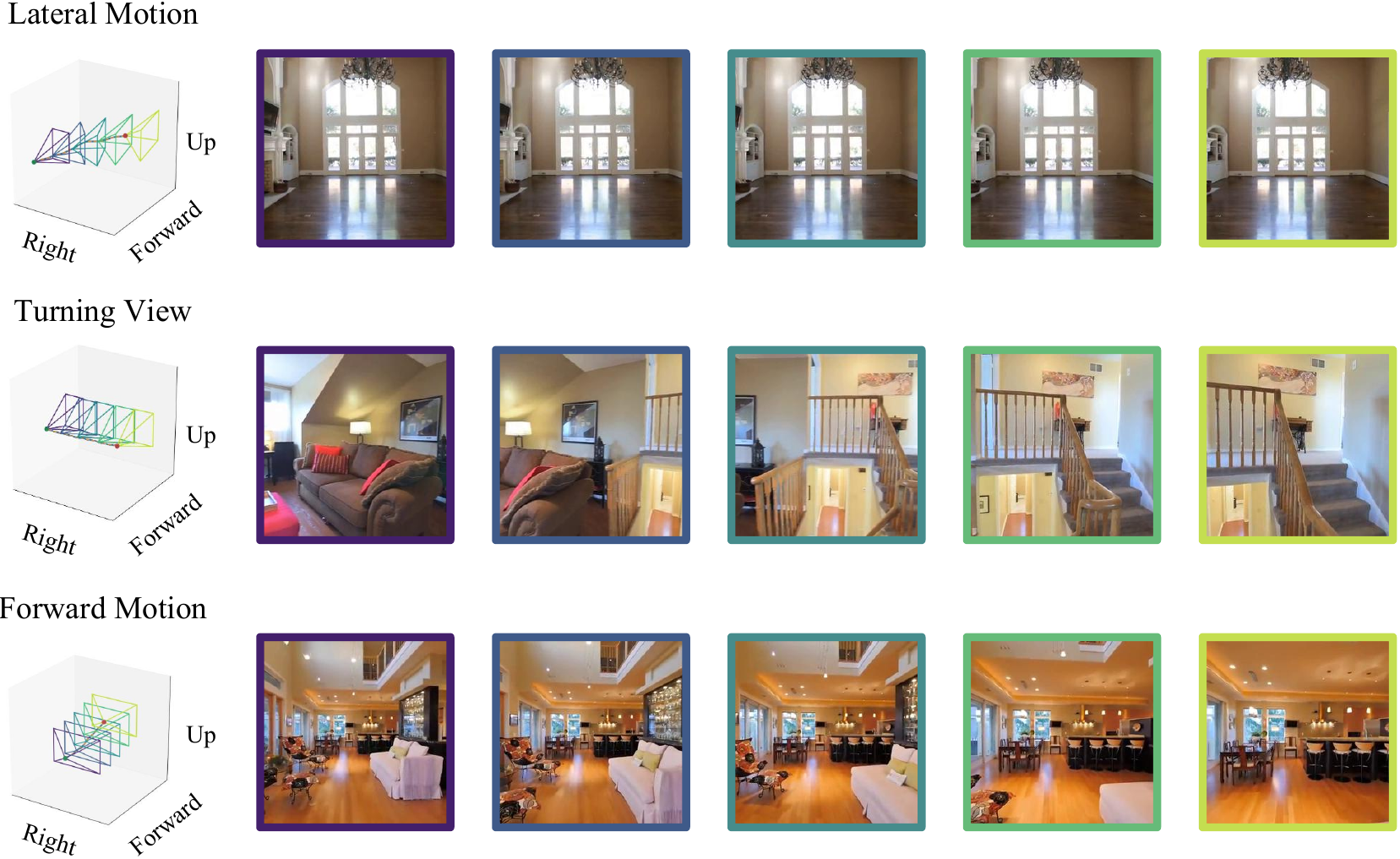}
    % \vspace{-1em}
    \caption{
    Representative camera trajectories and sampled views used to construct the RealEstate10K evaluation sequences.
    Rows show lateral motion, turning, and forward motion, respectively.
    Matching colors indicate corresponding camera poses and frames.
    }
    % \vspace{-2em}
    \label{fig:realestate_supp}
\end{figure}

\paragraph{RealEstate10K.}
We construct out-and-back trajectories from RealEstate10K~\cite{zhou2018stereo} to evaluate spatial consistency under viewpoint revisits.
For each video, we sample 30 frames and their corresponding camera poses at a stride of 4, then append both sequences in reverse order to form a 60-frame trajectory.
Representative source trajectories and sampled views are shown in Fig.~\ref{fig:realestate_supp}.
During evaluation, the model observes the first 4 RGB frames and autoregressively generates the remaining 56 frames in 4-frame chunks, conditioned on the camera trajectory.
We evaluate on 100 test clips and report reconstruction metrics against captured RGB references over all 56 generated frames, the 30-frame revisit segment, and the final frame, which revisits the initial observed view.

\begin{algorithm}[t]
\caption{Inference of COMET}
\label{alg:comet_inference}
\footnotesize

% Light-gray backgrounds (compile twice)
\begin{tikzpicture}[remember picture,overlay]
    \fill[black!5,rounded corners=2pt]
        ([xshift=-5pt,yshift=3ex]pic cs:mem-start)
        rectangle
        ([xshift=5pt,yshift=-0.8ex]pic cs:mem-end);

    \fill[black!5,rounded corners=2pt]
        ([xshift=-5pt,yshift=3ex]pic cs:gen-start)
        rectangle
        ([xshift=5pt,yshift=-0.8ex]pic cs:gen-end);
\end{tikzpicture}

\begin{algorithmic}[1]
\Require Historical observations $\mathbf{X}_{<t}$,
action sequence $\mathbf{U}_t$, target camera condition
$\mathbf{R}_t$, initial slots $\mathbf{M}_0$
\Ensure Generated frame $\hat{\mathbf{x}}_t$

% \Statex \tikzmark{mem-start}\textbf{Geometry Extractor}
% \hfill{\scriptsize\itshape
% \shortstack[r]{Slot-Based\\Compositional Memory}}
\Statex \tikzmark{mem-start}\textbf{Geometry Extractor}
\hfill\raisebox{-6pt}[0pt][0pt]{%
    \scriptsize\itshape
    \shortstack[r]{Slot-Based\\Compositional Memory}}

\State $\mathbf{Z}_{<t} \gets
    \operatorname{VAEEnc}(\mathbf{X}_{<t})$
\State $\mathbf{G} \gets
    \operatorname{GeometryExtractor}(\mathbf{Z}_{<t})$
\State $\widetilde{\mathbf{G}} \gets
    \operatorname{CameraEncode}(\mathbf{G})$

\Statex \textbf{Memory Aggregator}
\State $\mathbf{M} \gets \operatorname{SlotAttn}
    \bigl(p_q(\mathbf{M}_0),
    p_k(\widetilde{\mathbf{G}}),
    p_v(\widetilde{\mathbf{G}})\bigr)$%
    \hfill\tikzmark{mem-end}

\Statex

\Statex \tikzmark{gen-start}\textbf{Memory Predictor}
\hfill\raisebox{-6pt}[0pt][0pt]{%
    \scriptsize\itshape
    \shortstack[r]{Memory for\\Consistent Generation}}

\State $\begin{aligned}[t]
    \mathbf{Q}_t &= f_q(\mathbf{M},\mathbf{U}_t),\\
    \mathbf{K}_t &= f_k(\mathbf{R}_t),\quad
    \mathbf{V}_t = f_v(\mathbf{R}_t),\\
    \mathbf{H}_t &= \mathbf{Q}_t +
    \operatorname{CA}(\mathbf{Q}_t,\mathbf{K}_t,\mathbf{V}_t)
    \end{aligned}$
\State $\mathbf{H}_t \gets \mathbf{H}_t +
    \operatorname{SA}(\mathbf{H}_t)$
\State $\mathbf{S}_t \gets \mathbf{H}_t +
    \operatorname{FFN}(\mathbf{H}_t)$

\Statex \textbf{Region-Balanced Video Generation}
\State Sample $\mathbf{z}_t^{L} \sim
    \mathcal{N}(\mathbf{0},\mathbf{I})$

\For{$k_t=L,L-1,\ldots,1$}
    \State $\hat{\mathbf{v}}_t \gets
        \operatorname{DiT}_{\theta}
        (\mathbf{z}_t^{k_t},k_t,\mathbf{Z}_{<t};
        \mathbf{S}_t)$
    \State $\mathbf{z}_t^{k_t-1} \gets
        \operatorname{DiffusionStep}
        (\mathbf{z}_t^{k_t},\hat{\mathbf{v}}_t,k_t)$
\EndFor

\State $\hat{\mathbf{x}}_t \gets
    \operatorname{VAEDec}(\mathbf{z}_t^0)$%
    \hfill\tikzmark{gen-end}

\Statex
\State \Return $\hat{\mathbf{x}}_t$

\end{algorithmic}
\end{algorithm}

\section{Analysis of Compositional Memory}
\label{sec:compositional}

\subsection{Cross-View Consistency of Slot Assignments}

Historical observations depict the same scene from different viewpoints and are aggregated into a shared set of 16 memory slots.
This raises an important question: whether the shared slots maintain consistent associations with scene components despite viewpoint changes.
Our objective is consistency at the level of memory components, without binding individual semantic entities to fixed slot identities.
Within a jointly encoded history, the same slot should aggregate broadly similar scene content across views, while accommodating changes in image position, scale, and visibility.

\begin{figure}[t]
    \centering
    \includegraphics[width=0.48\textwidth]{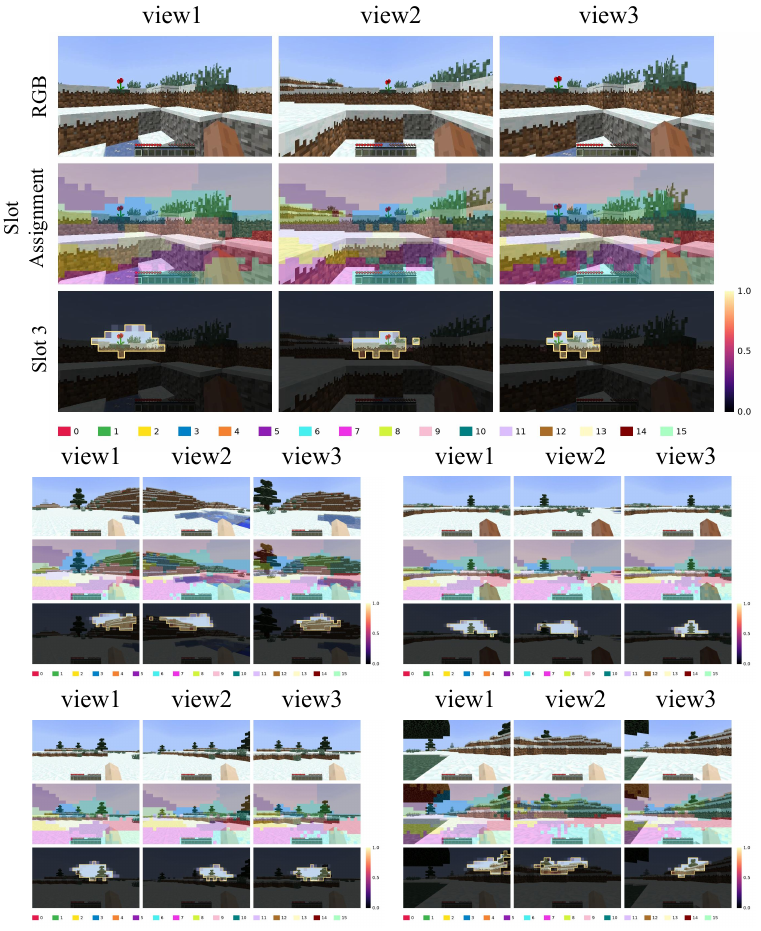}
    \vspace{-1em}
    \caption{
    \textbf{Cross-View Association Consistency. }Each example is organized into three rows. \textbf{Top:} input RGB images. \textbf{Middle:} final-iteration argmax slot assignments overlaid on RGB, with consistent slot colors within each example. \textbf{Bottom:} assignment probabilities for one selected slot, displayed using a shared scale of [0, 1]. Background dimming emphasizes high-response regions.
    }
    % \vspace{-2em}
    \label{fig:view_consistency}
\end{figure}

To examine this property, we visualize the final-iteration token-to-slot assignments of the memory aggregator on Minecraft (Fig.~\ref{fig:view_consistency}).
Three historical views are displayed for each example.
The argmax assignments reveal the coarse spatial organization of the shared memory, while the response maps show how one selected slot associates with scene content across views.
In the displayed examples, selected slots respond to broadly similar vegetation and terrain components, although their image-space footprints change with the viewpoint.
These qualitative observations support the intended cross-view consistency of memory aggregation, allowing multiple observations to contribute to a shared component representation.

\subsection{Effectiveness of Attention Allocation}

Our compositional memory is designed to retain the geometry of individual scene components and make this information accessible across the generated image.
This design is intended to mitigate the risk that a memory representation dominated by only part of the scene provides insufficient support for other components, potentially contributing to local inconsistencies.
By organizing scene information into predicted target slots, COMET aims to support spatially differentiated memory access during generation.

To examine this behavior, we visualize the generator's attention.
For each target query location $p$, we average attention across heads and normalize it over the model's $K$ memory sources, obtaining a distribution $\mathbf{a}_p$.
For COMET, these sources are the 16 predicted target memory slots.
We summarize attention concentration as
\begin{equation}
    C(p) = 1 - \frac{H(\mathbf{a}_p)}{\log K},
    \qquad
    H(\mathbf{a}_p) = -\sum_{k=1}^{K} a_{pk}\log a_{pk}.
\end{equation}
The resulting maps are bilinearly upsampled and overlaid on the corresponding generated frames.
Warmer colors indicate higher concentration within each method.

\begin{figure}[t]
    \centering
    \includegraphics[width=0.45\textwidth]{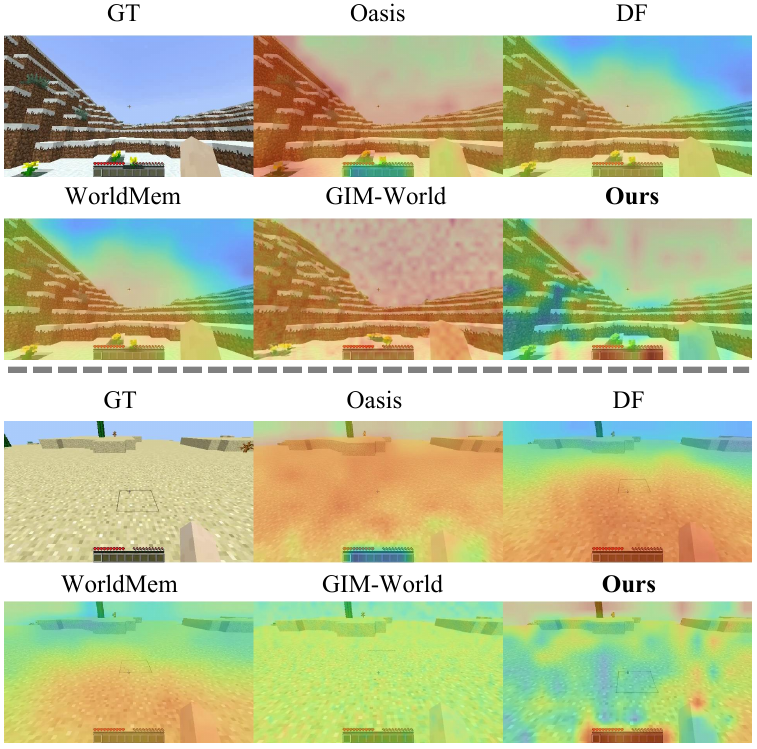}
    % \vspace{-2em}
    \caption{
    Memory attention visualization on Minecraft.
    Heatmaps overlay attention concentration $C(p)$ on each method's generated frame; GT shows the original reference.
    Warmer colors indicate more concentrated source distributions.
    Display ranges are normalized separately for each method and fixed throughout the sequence.
}
\label{fig:memory_attention}
\end{figure}

As shown in Figure~\ref{fig:memory_attention}, COMET exhibits varying attention concentration across foreground, terrain, and background regions.
These variations indicate that image locations query the shared slot set with different degrees of selectivity.
This provides qualitative support for spatially differentiated access to the compact memory, complementing the preceding analysis of its compositional organization.

\section{Revisit Consistency Analysis}
\label{sec:revisit}

\begin{table*}[t]
\centering
\caption{
\textbf{Revisit consistency and GT fidelity on Minecraft.}
We compare generated frames at revisited viewpoints matched by camera
position and orientation, and evaluate the corresponding return frames
against a shared VAE-reconstructed GT reference.
Annotations indicate changes relative to GIM-World.
}
\label{tab:minecraft_revisit_frame_level100}

\begingroup
\small
\setlength{\tabcolsep}{3pt}
\renewcommand{\arraystretch}{1.25}

% Center actual scores independently of their annotations.
\newcommand{\mcfvalue}[2]{%
  \makebox[8.8em][c]{%
    \makebox[0pt][c]{#1}%
    \makebox[0pt][l]{%
      \hspace{1.9em}{\scriptsize #2}%
    }%
  }%
}

\resizebox{\textwidth}{!}{%
\begin{tabular}{@{}l*{6}{c}@{\hspace{1.6em}}}
\toprule
\multicolumn{7}{c}{\textbf{Revisit comparison}} \\
\midrule
\multirow{2}{*}{Method}
& \multicolumn{2}{c}{LPIPS $\downarrow$}
& \multicolumn{2}{c}{SSIM $\uparrow$}
& \multicolumn{2}{c}{PSNR $\uparrow$ (dB)} \\
\cmidrule(lr){2-3}
\cmidrule(lr){4-5}
\cmidrule(lr){6-7}
& Avg & Max$^\dagger$
& Avg & Max$^\dagger$
& Avg & Max$^\dagger$ \\
\midrule

Oasis
& \mcfvalue{0.2870}{} & \mcfvalue{0.0387}{}
& \mcfvalue{0.8097}{} & \mcfvalue{0.6606}{}
& \mcfvalue{20.911}{} & \mcfvalue{30.818}{} \\

DF
& \mcfvalue{0.1067}{} & \mcfvalue{0.0263}{}
& \mcfvalue{\textbf{0.9227}}{} & \mcfvalue{\textbf{0.7938}}{}
& \mcfvalue{26.823}{} & \mcfvalue{32.726}{} \\

WorldMem
& \mcfvalue{0.1111}{} & \mcfvalue{\textbf{0.0024}}{}
& \mcfvalue{0.8878}{} & \mcfvalue{0.6900}{}
& \mcfvalue{30.885}{} & \mcfvalue{\textbf{47.004}}{} \\

GIM\_World
& \mcfvalue{0.1260}{} & \mcfvalue{0.0444}{}
& \mcfvalue{0.8927}{} & \mcfvalue{0.6050}{}
& \mcfvalue{31.752}{} & \mcfvalue{24.125}{} \\

\addlinespace[2pt]
\textbf{Ours}
& \mcfvalue{\textbf{0.1000}}{\textcolor{teal}{$\downarrow$20.67\%}}
& \mcfvalue{0.0026}{\textcolor{teal}{$\downarrow$94.23\%}}
& \mcfvalue{0.9052}{\textcolor{teal}{$\uparrow$1.40\%}}
& \mcfvalue{0.7860}{\textcolor{teal}{$\uparrow$29.92\%}}
& \mcfvalue{\textbf{35.412}}{\textcolor{teal}{$\uparrow$3.660 dB}}
& \mcfvalue{46.663}{\textcolor{teal}{$\uparrow$22.538 dB}} \\

\midrule
\multicolumn{7}{c}{\textbf{GT comparison}} \\
\midrule
\multirow{2}{*}{Method}
& \multicolumn{2}{c}{LPIPS $\downarrow$}
& \multicolumn{2}{c}{SSIM $\uparrow$}
& \multicolumn{2}{c}{PSNR $\uparrow$ (dB)} \\
\cmidrule(lr){2-3}
\cmidrule(lr){4-5}
\cmidrule(lr){6-7}
& Avg & Max$^\dagger$
& Avg & Max$^\dagger$
& Avg & Max$^\dagger$ \\
\midrule

Oasis
& \mcfvalue{0.3312}{} & \mcfvalue{0.3604}{}
& \mcfvalue{0.8075}{} & \mcfvalue{0.6740}{}
& \mcfvalue{19.039}{} & \mcfvalue{29.971}{} \\

DF
& \mcfvalue{0.1436}{} & \mcfvalue{0.0532}{}
& \mcfvalue{\textbf{0.9028}}{} & \mcfvalue{0.7714}{}
& \mcfvalue{28.275}{} & \mcfvalue{32.330}{} \\

WorldMem
& \mcfvalue{0.1267}{} & \mcfvalue{0.0188}{}
& \mcfvalue{0.8836}{} & \mcfvalue{0.6439}{}
& \mcfvalue{32.871}{} & \mcfvalue{44.233}{} \\

GIM\_World
& \mcfvalue{0.1643}{} & \mcfvalue{0.4333}{}
& \mcfvalue{0.8776}{} & \mcfvalue{0.5696}{}
& \mcfvalue{24.383}{} & \mcfvalue{23.174}{} \\

\addlinespace[2pt]
\textbf{Ours}
& \mcfvalue{\textbf{0.1005}}{\textcolor{teal}{$\downarrow$38.84\%}}
& \mcfvalue{\textbf{0.0168}}{\textcolor{teal}{$\downarrow$96.11\%}}
& \mcfvalue{0.9019}{\textcolor{teal}{$\uparrow$2.77\%}}
& \mcfvalue{\textbf{0.7737}}{\textcolor{teal}{$\uparrow$35.83\%}}
& \mcfvalue{\textbf{37.404}}{\textcolor{teal}{$\uparrow$13.021 dB}}
& \mcfvalue{\textbf{44.552}}{\textcolor{teal}{$\uparrow$21.378 dB}} \\

\bottomrule
\end{tabular}%
}
\endgroup
\end{table*}

\begin{table*}[t]
\centering
\caption{
\textbf{Revisit consistency and GT fidelity on RealEstate10K.}
We compare generated outward and return frames at identical camera poses,
excluding input-context pairs and short-gap pairs near the turnaround.
The corresponding return frames are also evaluated against GT.
Annotations indicate changes relative to WorldMem.
}
\label{tab:revisit_avg_max_30}

\begingroup
\small
\setlength{\tabcolsep}{3pt}
\renewcommand{\arraystretch}{1.25}

% Keep scores centered independently of their annotations.
\newcommand{\rcvalue}[2]{%
  \makebox[8.8em][c]{%
    \makebox[0pt][c]{#1}%
    \makebox[0pt][l]{%
      \hspace{1.9em}{\scriptsize\textcolor{teal}{#2}}%
    }%
  }%
}

\resizebox{\textwidth}{!}{%
\begin{tabular}{@{}l*{6}{c}@{\hspace{1.1em}}}
\toprule

% ==================== Revisit ====================
\multicolumn{7}{c}{\textbf{Revisit comparison}} \\
\midrule

\multirow{2}{*}{Method}
& \multicolumn{2}{c}{LPIPS $\downarrow$}
& \multicolumn{2}{c}{SSIM $\uparrow$}
& \multicolumn{2}{c}{PSNR $\uparrow$ (dB)} \\
\cmidrule(lr){2-3}
\cmidrule(lr){4-5}
\cmidrule(lr){6-7}
& Avg & Max$^\dagger$
& Avg & Max$^\dagger$
& Avg & Max$^\dagger$ \\
\midrule

DFoT
& \rcvalue{0.3873}{} & \rcvalue{0.3686}{}
& \rcvalue{0.5525}{} & \rcvalue{0.5248}{}
& \rcvalue{14.779}{} & \rcvalue{12.364}{} \\

GeometryForcing
& \rcvalue{0.3294}{} & \rcvalue{0.3083}{}
& \rcvalue{0.6237}{} & \rcvalue{0.5445}{}
& \rcvalue{16.364}{} & \rcvalue{12.796}{} \\

WorldMem
& \rcvalue{0.0698}{} & \rcvalue{0.0943}{}
& \rcvalue{0.9384}{} & \rcvalue{0.8799}{}
& \rcvalue{30.837}{} & \rcvalue{19.715}{} \\

\addlinespace[2pt]
\textbf{Ours}
& \rcvalue{\textbf{0.0646}}{$\downarrow$7.45\%}
& \rcvalue{\textbf{0.0620}}{$\downarrow$34.25\%}
& \rcvalue{\textbf{0.9480}}{$\uparrow$1.02\%}
& \rcvalue{\textbf{0.9459}}{$\uparrow$7.50\%}
& \rcvalue{\textbf{31.839}}{$\uparrow$1.002 dB}
& \rcvalue{\textbf{26.987}}{$\uparrow$7.272 dB} \\

\midrule

% ====================== GT =======================
\multicolumn{7}{c}{\textbf{GT comparison}} \\
\midrule

\multirow{2}{*}{Method}
& \multicolumn{2}{c}{LPIPS $\downarrow$}
& \multicolumn{2}{c}{SSIM $\uparrow$}
& \multicolumn{2}{c}{PSNR $\uparrow$ (dB)} \\
\cmidrule(lr){2-3}
\cmidrule(lr){4-5}
\cmidrule(lr){6-7}
& Avg & Max$^\dagger$
& Avg & Max$^\dagger$
& Avg & Max$^\dagger$ \\
\midrule

DFoT
& \rcvalue{0.4856}{} & \rcvalue{0.5174}{}
& \rcvalue{0.4555}{} & \rcvalue{0.4109}{}
& \rcvalue{13.525}{} & \rcvalue{12.416}{} \\

GeometryForcing
& \rcvalue{0.4573}{} & \rcvalue{0.4118}{}
& \rcvalue{0.4772}{} & \rcvalue{0.4315}{}
& \rcvalue{14.345}{} & \rcvalue{12.509}{} \\

WorldMem
& \rcvalue{0.2917}{} & \rcvalue{0.3155}{}
& \rcvalue{0.6458}{} & \rcvalue{0.5059}{}
& \rcvalue{17.803}{} & \rcvalue{14.391}{} \\

\addlinespace[2pt]
\textbf{Ours}
& \rcvalue{\textbf{0.2834}}{$\downarrow$2.84\%}
& \rcvalue{\textbf{0.2256}}{$\downarrow$28.50\%}
& \rcvalue{\textbf{0.6604}}{$\uparrow$2.27\%}
& \rcvalue{\textbf{0.6064}}{$\uparrow$19.88\%}
& \rcvalue{\textbf{18.037}}{$\uparrow$0.234 dB}
& \rcvalue{\textbf{16.491}}{$\uparrow$2.100 dB} \\

\bottomrule
\end{tabular}%
}
\endgroup
\vspace{-1em}
\end{table*}

To more directly assess the effectiveness of our proposed compositional
memory, we evaluate generation at viewpoints encountered earlier in the
trajectory. Specifically, we pair an image generated during an earlier
visit with an image generated when the camera returns to the same or a
closely matched viewpoint. Comparing these two generated observations
measures how well the model preserves previously generated scene content.
We additionally compare the generated revisit image with its corresponding
GT reference to assess reconstruction fidelity. This joint evaluation
distinguishes consistent preservation of scene content from repeatedly
generating the same inaccurate appearance.

\section{Additional Qualitative Results}
\label{sec:qualitative}
\vspace{-0.3em}

\begin{figure*}[p]
    \centering
    \includegraphics[width=\textwidth]{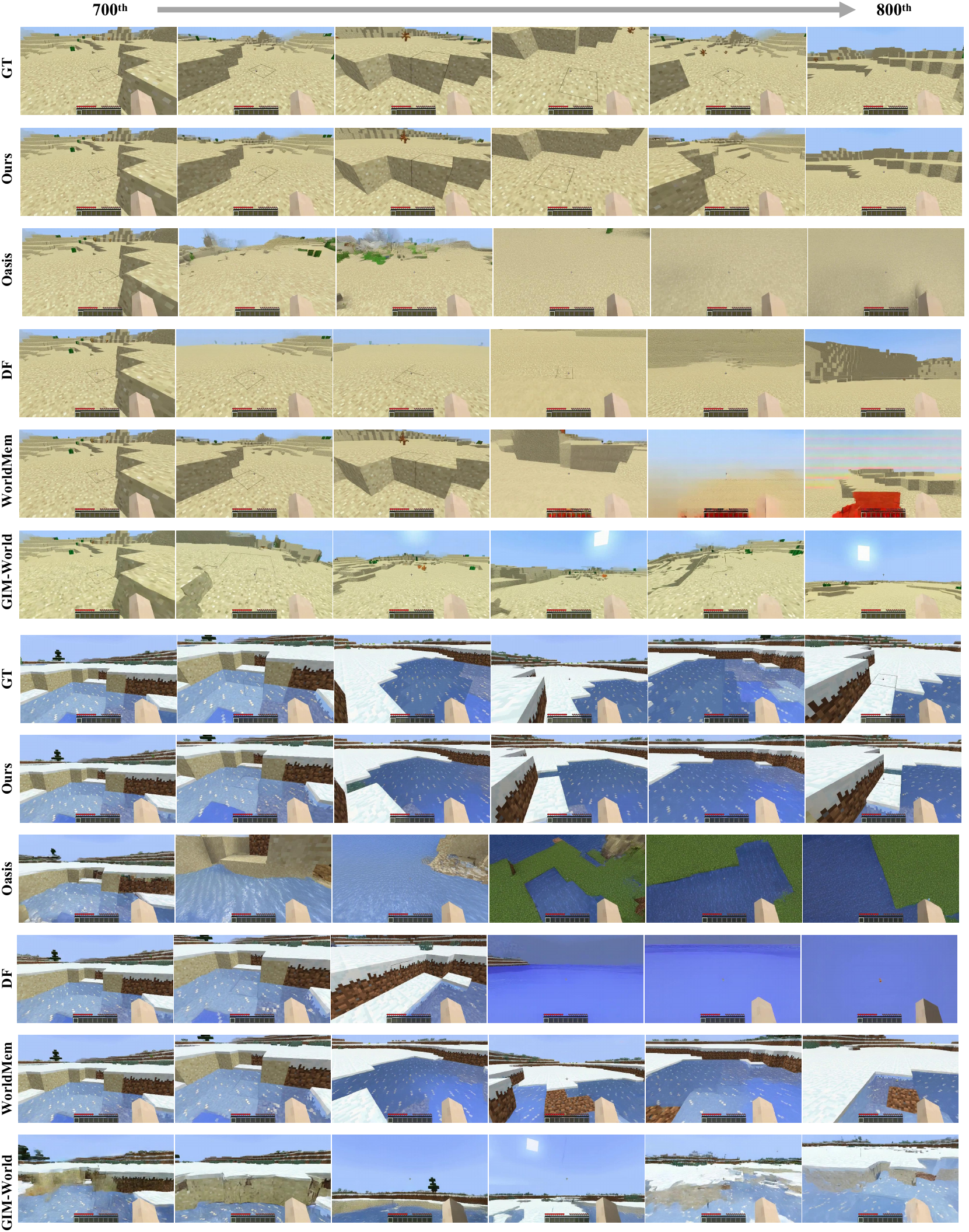}
    \vspace{-2em}
    \caption{
    Additional qualitative comparisons of long-horizon generation on Minecraft. We compare COMET with baselines across temporally ordered frames. COMET better preserves scene structures and local details, maintaining spatial consistency throughout generation.
    }
    % \vspace{-2em}
    \label{fig:supp_vis1}
\end{figure*}

\begin{figure*}[p]
    \centering
    \includegraphics[width=\textwidth]{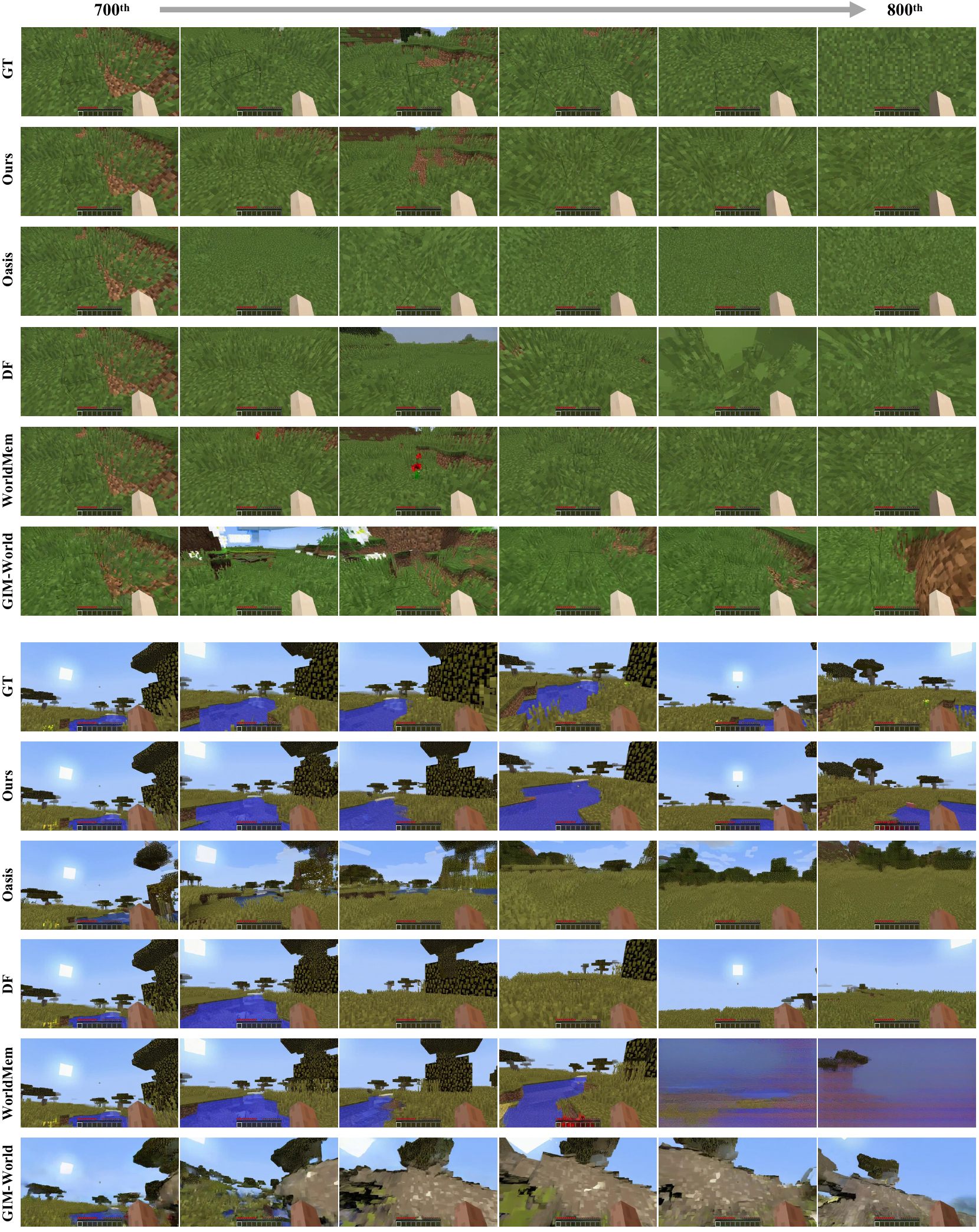}
    \vspace{-2em}
    \caption{
    Additional qualitative comparisons of long-horizon generation on Minecraft. We compare COMET with baselines across temporally ordered frames. COMET better preserves scene structures and local details, maintaining spatial consistency throughout generation.
    }
    % \vspace{-2em}
    \label{fig:supp_vis2}
\end{figure*}

\begin{figure*}[p]
    \centering
    \includegraphics[width=\textwidth]{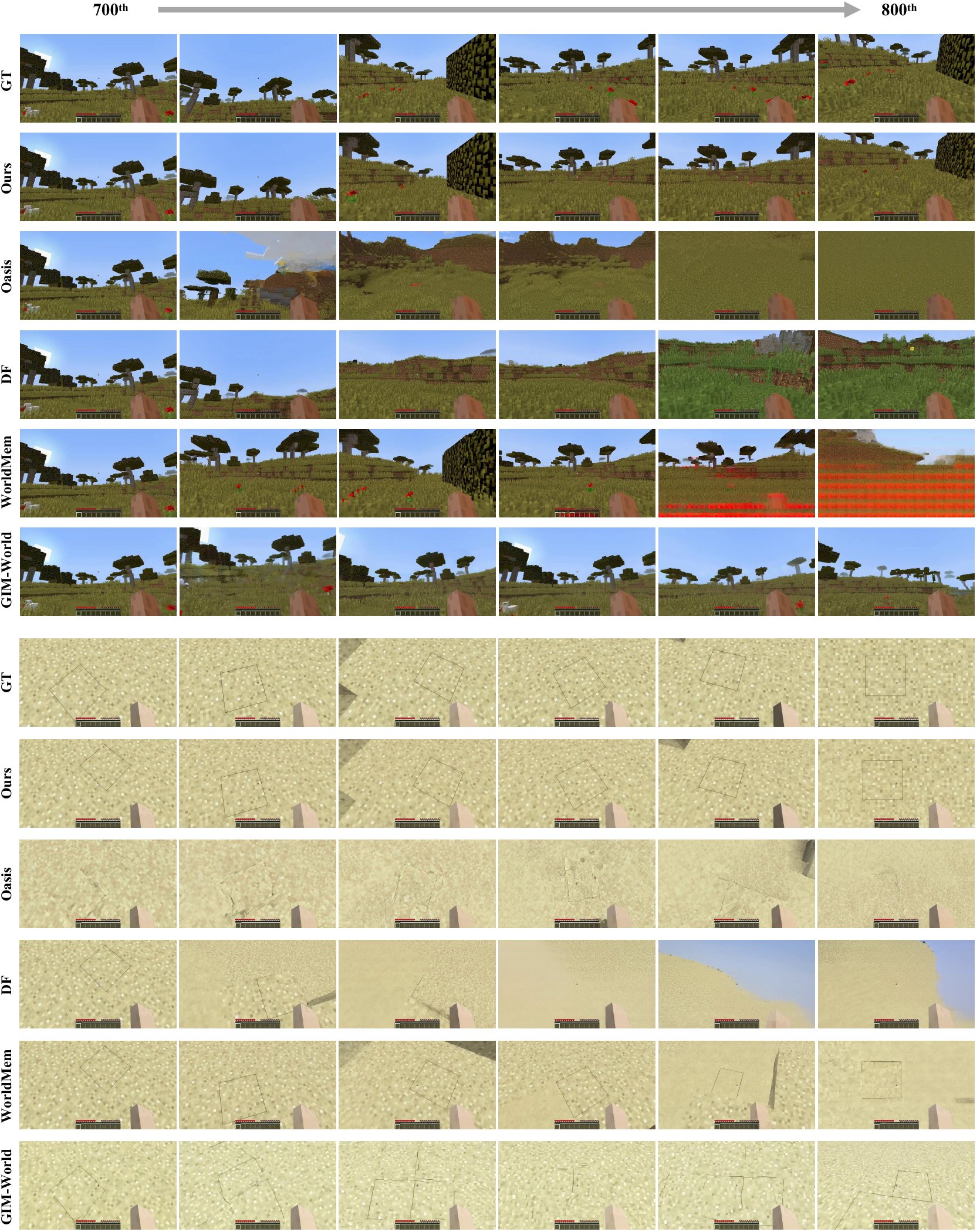}
    \vspace{-2em}
    \caption{
    Additional qualitative comparisons of long-horizon generation on Minecraft. We compare COMET with baselines across temporally ordered frames. COMET better preserves scene structures and local details, maintaining spatial consistency throughout generation.
    }
    % \vspace{-2em}
    \label{fig:supp_vis3}
\end{figure*}

\begin{figure*}[p]
    \centering
    \includegraphics[width=\textwidth]{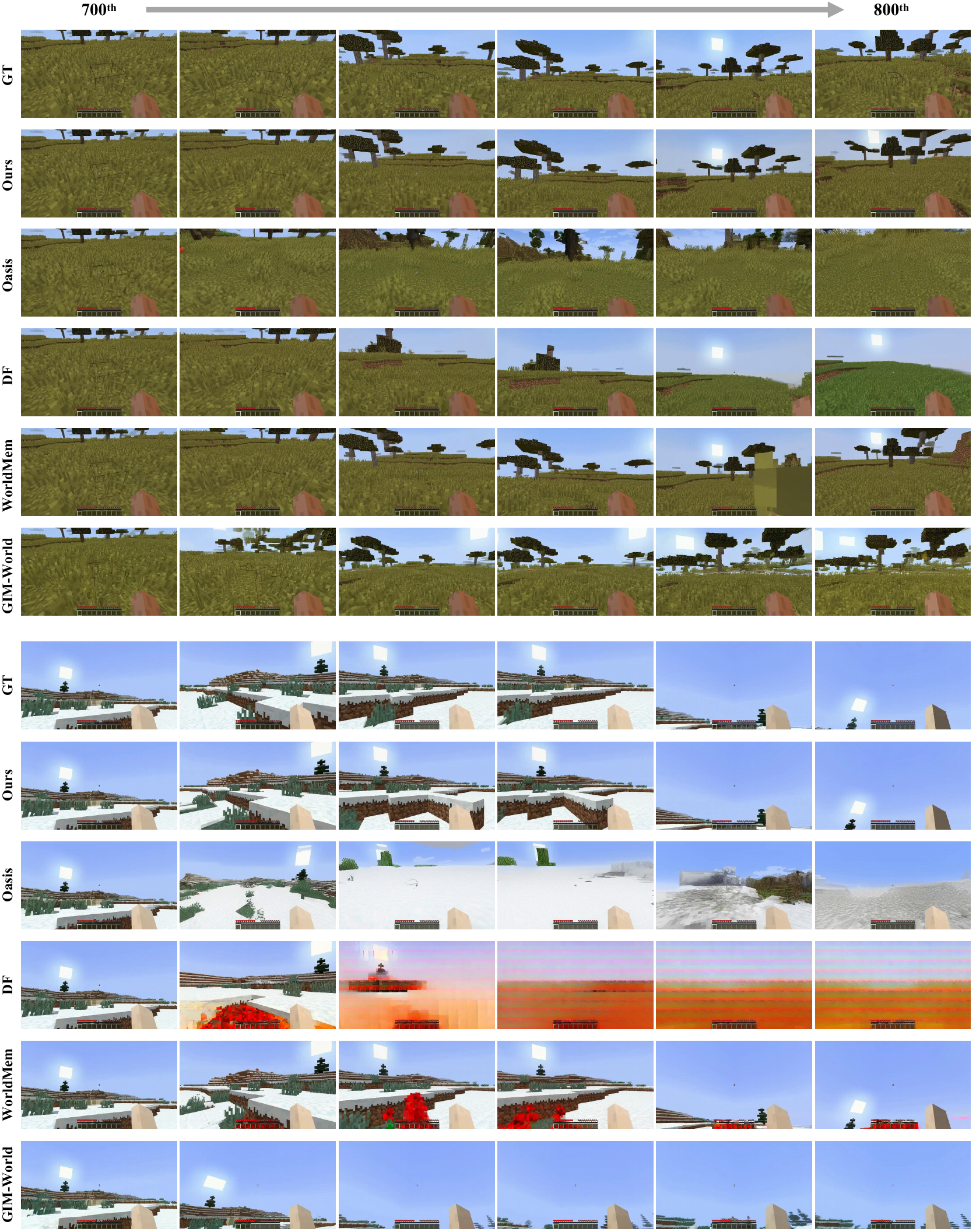}
    \vspace{-2em}
    \caption{
    Additional qualitative comparisons of long-horizon generation on Minecraft. We compare COMET with baselines across temporally ordered frames. COMET better preserves scene structures and local details, maintaining spatial consistency throughout generation.
    }
    % \vspace{-2em}
    \label{fig:supp_vis4}
\end{figure*}

\begin{figure*}[p]
    \centering
    \includegraphics[width=\textwidth]{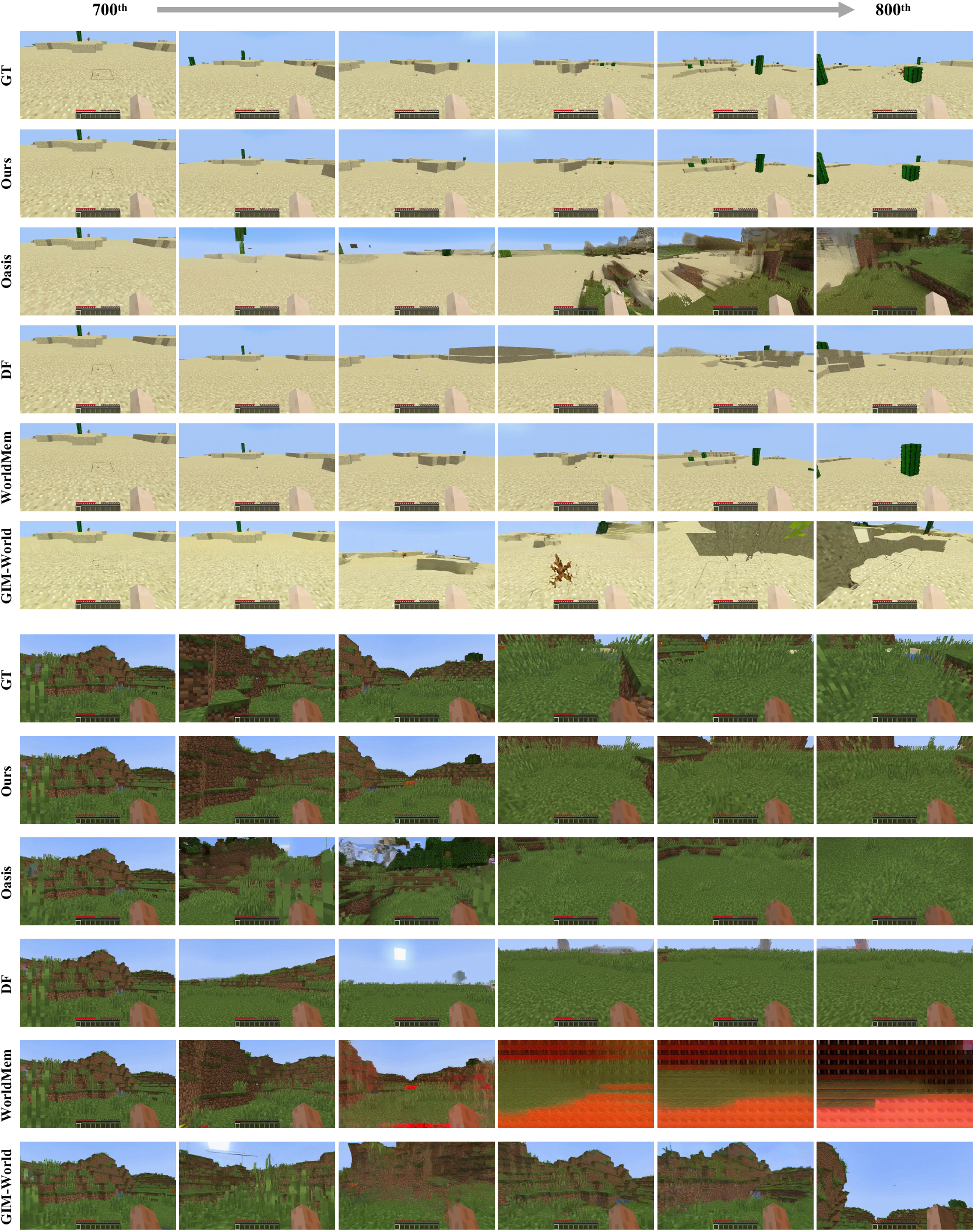}
    \vspace{-2em}
    \caption{
    Additional qualitative comparisons of long-horizon generation on Minecraft. We compare COMET with baselines across temporally ordered frames. COMET better preserves scene structures and local details, maintaining spatial consistency throughout generation.
    }
    % \vspace{-2em}
    \label{fig:supp_vis5}
\end{figure*}

We provide additional qualitative comparisons on Minecraft across diverse environments and camera trajectories, as shown in Figs.~\ref{fig:supp_vis1}--\ref{fig:supp_vis5}.
% Compared with baselines, COMET better preserves scene geometry and local appearance throughout long-horizon generation.
While baseline methods often exhibit geometric distortions, appearance drift, and missing scene details as generation progresses, COMET maintains more stable scene structures and visual consistency across successive viewpoints.
% These additional results further demonstrate the effectiveness of compositional memory in spatially consistent world generation.

% \section{Limitations}
% \label{sec:limitation}

\section{Discussion}
Recent efforts increasingly connect video understanding with geometric reconstruction~\cite{wang2026raymap3r,wu2026consistent,gao2026list3r,wang2026cognimap3d,gao2026construct3r} and incorporate spatial representations into multimodal reasoning and future scene modeling~\cite{wang2026sight,wang2026kepler4d,tao2026foreact3d}. Following this broader direction, COMET organizes geometry-aware features into spatial components, encouraging the model to retain and reuse information from different scene regions more effectively during generation. 
However, the association between learned slots and specific geometric structures or semantic entities remains implicit.
In future work, we will explore more explicit geometric and semantic grounding of these slots, linking compositional memories to persistent 3D structures and language-grounded entities to support more interpretable memory and richer spatial reasoning.
{
    \small
    \bibliographystyle{ieeenat_fullname}
    \bibliography{main}
}
% \clearpage
% {
%     \small
%     \bibliographystyle{ieeenat_fullname}
%     \bibliography{main}
% }
\end{document}